\documentclass[final,5p,times,twocolumn,number,sort&compress]{elsarticle}

\graphicspath{{./figures/}}

\usepackage{amsmath}
\usepackage{amssymb}
\usepackage{lmodern}

\usepackage{balance}
\usepackage{graphicx}
\usepackage{float}
\usepackage{multirow}
\usepackage{booktabs}
\usepackage{placeins}
\usepackage{verbatim}
\usepackage{xcolor}
\usepackage{colortbl}

\usepackage{tikz}
\usepackage{pgfplots}
\pgfplotsset{compat=1.18}
\usepgfplotslibrary{groupplots}
\usetikzlibrary{arrows.meta,positioning,fit,backgrounds,calc,shapes.geometric}

\usepackage{hyperref}

\newcommand{\fcell}[1]{%
    \ifdim#1pt>0.799pt
        \cellcolor{teal!60}%
    \else
        \ifdim#1pt>0.599pt
            \cellcolor{teal!45}%
        \else
            \ifdim#1pt>0.399pt
                \cellcolor{teal!30}%
            \else
                \ifdim#1pt>0.199pt
                    \cellcolor{teal!15}%
                \else
                    \cellcolor{teal!5}%
                \fi
            \fi
        \fi
    \fi
    #1%
}

\restylefloat{figure}
\floatstyle{plaintop}
\restylefloat{table}

\biboptions{numbers,sort&compress}

\begin{document}

\begin{frontmatter}

\title{Trustworthy AI for Aviation Safety: Ontology-Defined Graph Learning, Cross-Dataset Reliability, and Confidence-Based Human Oversight}

\author[a]{Aziida Nanyonga}
\ead{aziida.nanyonga@kfupm.edu.sa}

\author[b]{Mustafa Tahsin Y{\i}lmaz}
\ead{myilmaz@kau.edu.sa}

\author[c]{Ugur Turhan\corref{cor1}}
\ead{u.turhan@unsw.edu.au}

\author[c]{Graham Wild\corref{cor1}}
\ead{g.wild@unsw.edu.au}

\author[a]{Amir Hussain}
\ead{amir.hussain@kfupm.edu.sa}

\cortext[cor1]{Corresponding authors.}

\address[a]{SDAIA--KFUPM Joint Research Center for AI,
King Fahd University of Petroleum and Minerals,
Dhahran 31261, Saudi Arabia}

\address[b]{Department of Industrial Engineering,
Faculty of Engineering, King Abdulaziz University,
Jeddah 21589, Saudi Arabia}

\address[c]{School of Science,
University of New South Wales,
Canberra, ACT 2612, Australia}












\begin{abstract}
Reliable artificial intelligence (AI) for safety-critical engineering requires not only accurate predictions but also uncertainty-aware decision mechanisms that support appropriate human oversight. This study presents a trustworthy AI framework for structured aviation safety analysis, integrating ontology-defined semantic prediction, graph learning, probability calibration, and selective decision-making. A benchmark comprising 650 aviation occurrence narratives from the National Transportation Safety Board (NTSB) and the Australian Transport Safety Bureau (ATSB) was constructed using a narrative-only annotation protocol covering 16 concept and relation categories. Frozen RoBERTa representations and narrative-derived linguistic graphs were used to compare five text-based and graph-based architectures. Evaluation incorporated a locked subset of 100 AI-assisted, researcher-batch-approved narratives. On the NTSB test subset, the graph convolutional network (GCN), relational graph convolutional network (R-GCN), and self-only heterogeneous graph transformer (HGT) achieved Micro-F1 scores of 0.8850, 0.8844, and 0.8858, respectively. R-GCN achieved the highest external Micro-F1 of 0.8596, while structural ablation revealed no aggregate performance advantage from full heterogeneous message passing. Validation-derived temperature scaling reduced the external R-GCN Brier score from 0.1325 to 0.1265. A confidence-based accept--verify--abstain policy separated narratives into groups with progressively higher prediction error, with external abstention rates ranging from 42\% to 48\%. These findings challenge the assumption that architectural complexity necessarily improves predictive reliability and demonstrate the potential of selective prediction to prioritise human oversight under cross-dataset distribution differences. The framework provides a foundation for reliability-aware engineering decision support with explicitly bounded automated decision-making.
\end{abstract}


\end{frontmatter}

\section{Introduction}
\label{sec:introduction}

The increasing integration of artificial intelligence (AI) into engineering systems creates opportunities for knowledge discovery, automated analysis, and decision support, while introducing new challenges concerning reliability, accountability, and human oversight. These challenges are particularly important in safety-critical environments, where incorrect predictions, unsupported interpretations, and excessive reliance on automated systems may compromise engineering judgement. Recent research on hybrid human--AI engineering systems consequently emphasises the need to integrate computational intelligence with human expertise and appropriate mechanisms for controlling automated decisions \citep{trappey2026human,trappey2026hybrid}. Within this context, trustworthy AI requires not only predictive effectiveness but also an understanding of when automated outputs remain reliable, when additional verification is necessary, and when decisions should be deferred.

Aviation safety analysis represents a knowledge-intensive engineering application in which investigators examine interactions among human actions, operational decisions, technical conditions, environmental factors, procedural requirements, and event consequences. Although investigation narratives preserve substantial information concerning these interactions, their unstructured nature limits systematic knowledge discovery and reuse. Advances in natural language processing (NLP) and pretrained language models have improved the identification of safety-relevant information, while knowledge graphs (KGs) provide complementary mechanisms for representing heterogeneous concepts and relationships. Recent aviation safety studies have demonstrated the potential of knowledge-based approaches for accident causation analysis, information integration, and knowledge-grounded reasoning \citep{xu2024causation,wang2024information,cheng2026ashckg,lin2026ai4airsafe}. Nevertheless, the reliability of structured semantic predictions remains an important consideration when extracted information is intended to support subsequent engineering analysis.

Graph neural networks (GNNs) offer a mechanism for integrating contextual representations with structural information. Graph convolutional networks (GCNs) aggregate neighbouring node information \citep{kipf2017semi}, relational graph convolutional networks (R-GCNs) distinguish different relation types \citep{schlichtkrull2018modeling}, and heterogeneous graph transformers (HGTs) incorporate type-dependent transformations and attention mechanisms \citep{hu2020heterogeneous}. However, greater architectural expressiveness does not necessarily improve predictive reliability, particularly when supervision is limited or graph connectivity introduces information already captured by contextual language representations. Establishing the contribution of structural information therefore requires controlled architectural comparisons and ablation rather than assuming that increasingly complex graph representations provide superior engineering intelligence.

A further challenge concerns the reliability of AI systems across heterogeneous reporting environments. Aviation investigation organisations may differ in narrative structure, terminology, investigative practices, and the distribution of safety-related information. Such differences may influence predictive performance, probability calibration, and the reliability of confidence-based decisions. Recent research on uncertainty-aware aviation hazard identification has highlighted the importance of quantifying predictive uncertainty and evaluating model behaviour under unfamiliar conditions \citep{hou2025trustworthy}. Consequently, external evaluation and calibration transfer are essential considerations when assessing whether a predictive framework remains informative beyond its original development environment.

Selective prediction provides a mechanism for limiting unconditional automation by allowing uncertain predictions to be deferred \citep{chow1970optimum,geifman2017selective}. Combined with predefined decision rules, selective prediction can support hybrid human--AI workflows by distinguishing outputs eligible for acceptance from those requiring verification or abstention. The effectiveness of such a mechanism depends on whether predictive confidence meaningfully separates lower-error and higher-error cases and whether this separation remains informative across different reporting environments. These considerations are closely aligned with trustworthy engineering AI, where uncertainty-aware decision control and appropriate human supervision are important prerequisites for responsible automation.

Despite advances in aviation NLP, graph-based knowledge representation, and trustworthy AI, the joint assessment of architectural complexity, external predictive reliability, calibration transfer, and confidence-based human oversight remains insufficiently characterised. In particular, it is necessary to establish whether narrative-derived graph structures improve ontology-defined semantic prediction, whether calibration parameters remain useful across reporting organisations, and whether selective decision mechanisms consistently identify narratives requiring additional assessment.

To address these challenges, this study develops a trustworthy AI framework using aviation occurrence narratives from the National Transportation Safety Board (NTSB) and the Australian Transport Safety Bureau (ATSB). The framework integrates ontology-defined semantic prediction, contextual RoBERTa representations, narrative-specific linguistic graphs, comparative graph learning, probability calibration, and an \textit{accept--verify--abstain} decision policy. Its principal contributions are as follows:

\begin{itemize}

    \item A structured aviation safety benchmark comprising 650 occurrence narratives and 16 ontology-defined semantic prediction categories, supported by a narrative-only annotation protocol, mixed-supervision learning, and explicitly documented reference uncertainty.

    \item A controlled comparison of a text-only multilayer perceptron (MLP), GCN, R-GCN, HGT, and self-only HGT, including structural ablation to assess whether heterogeneous message passing improves predictive performance beyond simpler architectures.

    \item A cross-dataset reliability assessment integrating external predictive evaluation, probability calibration, calibration transfer, and narrative-level bootstrap uncertainty estimation to characterise model behaviour across different aviation reporting environments.

    \item A confidence-based selective decision framework that evaluates whether predefined acceptance, verification, and abstention actions distinguish narratives with different levels of prediction error, providing a computational mechanism for prioritising human oversight.

\end{itemize}

The proposed framework contributes to trustworthy engineering informatics by jointly evaluating semantic prediction, architectural effectiveness, probabilistic reliability, and controlled automated decision-making. Its purpose is to support retrospective aviation safety analysis rather than replace formal investigation procedures, independently establish accident causation, or demonstrate autonomous agentic reasoning.

The remainder of this paper is organised as follows. Section~\ref{sec:related_work} reviews the relevant literature. Section~\ref{sec:methodology} presents the methodological framework and experimental protocol. Section~\ref{sec:results} reports the experimental findings, while Section~\ref{sec:discussion} discusses their engineering implications, limitations, and directions for future research. Finally, Section~\ref{sec:conclusion} concludes the study.


\section{Related Work}
\label{sec:related_work}

\subsection{Aviation Safety NLP and Knowledge Representation}
\label{subsec:related_aviation_nlp}

NLP and machine learning have increasingly been applied to
aviation occurrence narratives to support systematic safety
analysis, knowledge discovery, and risk identification.
Previous studies using Australian aviation safety reports
have investigated deep learning approaches for occurrence
classification, NLP-based prediction of injury severity,
and multi-head attention-based Transformer architectures
for causal-factor prediction, demonstrating the potential
of narrative-driven predictive modelling for aviation
safety analysis
\citep{nanyonga2025deep,nanyonga2025injury}.
More recent developments in domain-specific language
modelling, including Aviation-BERT and SafeAeroBERT,
have further motivated the use of contextual representations
adapted to aerospace and safety-related terminology
\citep{chandra2023aviationbert,nanyonga2026transformer,andrade2023safeaerobert}.
Although these approaches support occurrence classification
and safety information identification, conventional
document-level classification does not explicitly represent
the heterogeneous concepts and relationships underlying
aviation occurrences.

KGs provide a complementary mechanism for organising aviation safety information through structured representations of entities, events, and semantic relationships. For example, Xu et al.~\citep{xu2024causation} developed an aviation accident causation KG to examine relationships among accident-related factors, while Chen et al.~\citep{wang2024information} investigated LLM-based information extraction for aviation accident causation knowledge graphs. Related research has also explored Transformer-based causality extraction from aviation accident reports \citep{chen2026arcem}. Domain-specific ontologies complement these approaches by defining semantic categories and relationship boundaries, thereby supporting consistent distinctions between initiating mechanisms, contributing factors, operational conditions, and event consequences.

Recent investigations into decomposed relation extraction
from aviation accident narratives have further examined
the challenges of structured safety knowledge discovery
under relational sparsity
\citep{nanyonga2026decomposed}, while research comparing
zero-shot and retrieval-grounded prompting with small
language models has explored alternative mechanisms for
grounded aviation safety knowledge extraction
\citep{nanyonga2026smollm2}.
These complementary research directions motivate the
assessment of ontology-defined semantic predictions,
particularly with respect to architectural effectiveness,
reference uncertainty, cross-dataset reliability, and
confidence-based decision control.

Recent advances in large language models (LLMs) have further expanded the potential for knowledge-grounded aviation safety analysis. The Aviation Safety Hazard Causal Knowledge Graph (ASH-CKG) integrates LLM-assisted extraction, graph retrieval, and reasoning for aviation hazard identification \citep{cheng2026ashckg}, while AI4AirSafe combines event and temporal information within a hybrid KG--LLM framework for accident causal reasoning \citep{lin2026ai4airsafe}. Nevertheless, generative approaches remain susceptible to unsupported interpretations, particularly when narrative evidence does not establish explicit causal relationships.

LLM-assisted annotation also provides opportunities to reduce the burden of developing specialised engineering datasets, although automatically generated labels may introduce systematic errors and annotation-model biases. When related annotation mechanisms are employed during model development and evaluation, predictive performance may partly reflect agreement with the annotation model rather than independently established semantic correctness. Explicit annotation provenance, evidence requirements, uncertainty handling, and researcher assessment are therefore necessary to support transparent interpretation of experimental findings.

Unlike approaches designed to reconstruct complete occurrence-specific KGs, the present study investigates occurrence-level semantic category prediction. The domain ontology defines the prediction targets, while the computational graphs are constructed directly from the input narratives. This distinction enables structured semantic learning without supplying reference graph annotations to the predictive architectures.

\subsection{Contextual Representations and Graph-Based Learning}
\label{subsec:related_graph_learning}

Pretrained language models, including RoBERTa \citep{liu2019roberta}, provide contextual representations capable of capturing semantic and syntactic dependencies within unstructured narratives. Nevertheless, aviation occurrences frequently involve interactions among multiple factors, motivating the investigation of graph-based representations that explicitly encode structural relationships between linguistic elements. Recent research on heterogeneous text graph construction for imbalanced aviation report risk analysis further illustrates the relevance of structural learning to aviation safety applications \citep{zhuang2026kemhgcn}. GNNs provide a computational mechanism for integrating these relationships with contextual node representations through neighbourhood aggregation and message passing.

GCNs aggregate information from neighbouring nodes through graph-based propagation \citep{kipf2017semi}, whereas R-GCNs introduce relation-specific transformations to distinguish heterogeneous forms of connectivity \citep{schlichtkrull2018modeling}. HGTs extend this formulation through node- and relation-type-dependent transformations and attention mechanisms \citep{hu2020heterogeneous}. These architectures offer progressively richer mechanisms for representing structural dependencies, although increased expressiveness may also introduce computational complexity, redundant information, and additional estimation requirements.

The effectiveness of graph learning depends on the informational content of the underlying graph structure. When contextual language representations already capture substantial linguistic dependencies, additional message passing may provide limited complementary information or introduce noisy neighbourhood interactions. These considerations are particularly relevant when training data are limited and semantic supervision is imperfect. Architectural complexity should therefore be evaluated empirically rather than treated as an independent indicator of predictive reliability.

The present study addresses this issue through a controlled comparison of contextual text representations, homogeneous graph propagation, relation-aware graph learning, and heterogeneous attention. A self-only HGT configuration additionally enables assessment of the contribution of inter-node message passing while retaining the corresponding heterogeneous architecture. By separating ontology-defined prediction targets from narrative-derived computational graphs, the experimental framework investigates the incremental value of structural learning under a common semantic prediction formulation.

\subsection{Trustworthy Hybrid Human--AI Engineering Systems}
\label{subsec:related_trustworthy_ai}

The increasing integration of AI into engineering systems has created a need for methodological frameworks that jointly address predictive effectiveness, reliability, accountability, and appropriate human supervision. Research on hybrid human--AI engineering systems emphasises the complementary roles of computational intelligence and human expertise in supporting engineering activities \citep{trappey2026human,trappey2026hybrid}. The integration of advanced human--computer interaction into intelligent engineering further highlights the importance of designing systems that facilitate meaningful interaction between human expertise and computational capabilities \citep{lee2024connecting}. Applications of generative AI to inventive process visualisation similarly illustrate the potential of AI-assisted information representation to support human understanding in knowledge-intensive engineering tasks \citep{trappey2025visualisation}.

Within aviation, research on human--AI hybrid systems and human factors in air traffic management provides a complementary perspective on the importance of human supervision and coordinated decision-making \citep{xia2026systematic}. Effective collaboration in high-risk aviation environments additionally depends on maintaining compatible situational interpretations, appropriate information exchange, and coordinated responses to uncertainty \citep{li2026shared}. These considerations highlight the importance of designing AI systems that communicate their limitations and support informed human intervention rather than assuming unrestricted automated decision-making.

Predictive uncertainty is particularly important when AI-generated information is used to support safety-related engineering analysis. Hou et al.~\citep{hou2025trustworthy} developed an uncertainty-aware aviation hazard identification framework incorporating Bayesian deep learning, uncertainty decomposition, and adjustable decision thresholds. Their evaluation under unfamiliar hazard conditions highlights the importance of quantifying predictive uncertainty beyond conventional classification performance. The present study extends this reliability-oriented perspective to ontology-defined semantic prediction by examining architectural effectiveness, probability calibration, and confidence-based routing across independent aviation reporting sources.

Probability calibration assesses the consistency between predicted probabilities and observed reference outcomes. The Brier score measures probabilistic prediction error \citep{brier1950verification}, while negative log-likelihood (NLL) and expected calibration error (ECE) provide complementary assessments of probability quality and confidence reliability. Temperature scaling offers a computationally efficient post-hoc calibration method that adjusts predicted probabilities without modifying learned model parameters \citep{guo2017calibration}. However, calibration parameters estimated within one reporting environment may not remain equally effective when applied to another because narrative characteristics, semantic category distributions, and prediction error patterns may differ.

Selective prediction provides a complementary mechanism for controlling automated decisions by retaining comparatively confident predictions and deferring less confident outputs. Originating from classification with a reject option \citep{chow1970optimum}, selective classification evaluates the relationship between prediction coverage and error \citep{geifman2017selective}. In hybrid human--AI engineering systems, this principle can support differentiated decision policies in which predictions are accepted, prioritised for human verification, or deferred through abstention. Such mechanisms provide an explicit means of bounding automated decisions, although their effectiveness depends on whether confidence reliably distinguishes lower-error from higher-error cases.

Despite these advances, the literature provides limited integrated evidence concerning the relationship between architectural complexity, external semantic prediction performance, calibration transfer, and selective decision behaviour in aviation safety narrative analysis. Furthermore, prediction risk measured against semantic references must be distinguished from operational aviation risk, while confidence-based deferral must not be equated with demonstrated human--AI collaboration effectiveness.

The present study addresses these gaps through a unified experimental framework that combines ontology-defined semantic learning, comparative graph architectures, external evaluation, probability calibration, and confidence-based selective decision-making. Its contribution lies in the joint empirical assessment of these components as a foundation for reliability-aware engineering decision support and bounded automated decision-making under human oversight.

\section{Materials and Methods}
\label{sec:methodology}

\subsection{Overall Research Framework}
\label{subsec:research_framework}

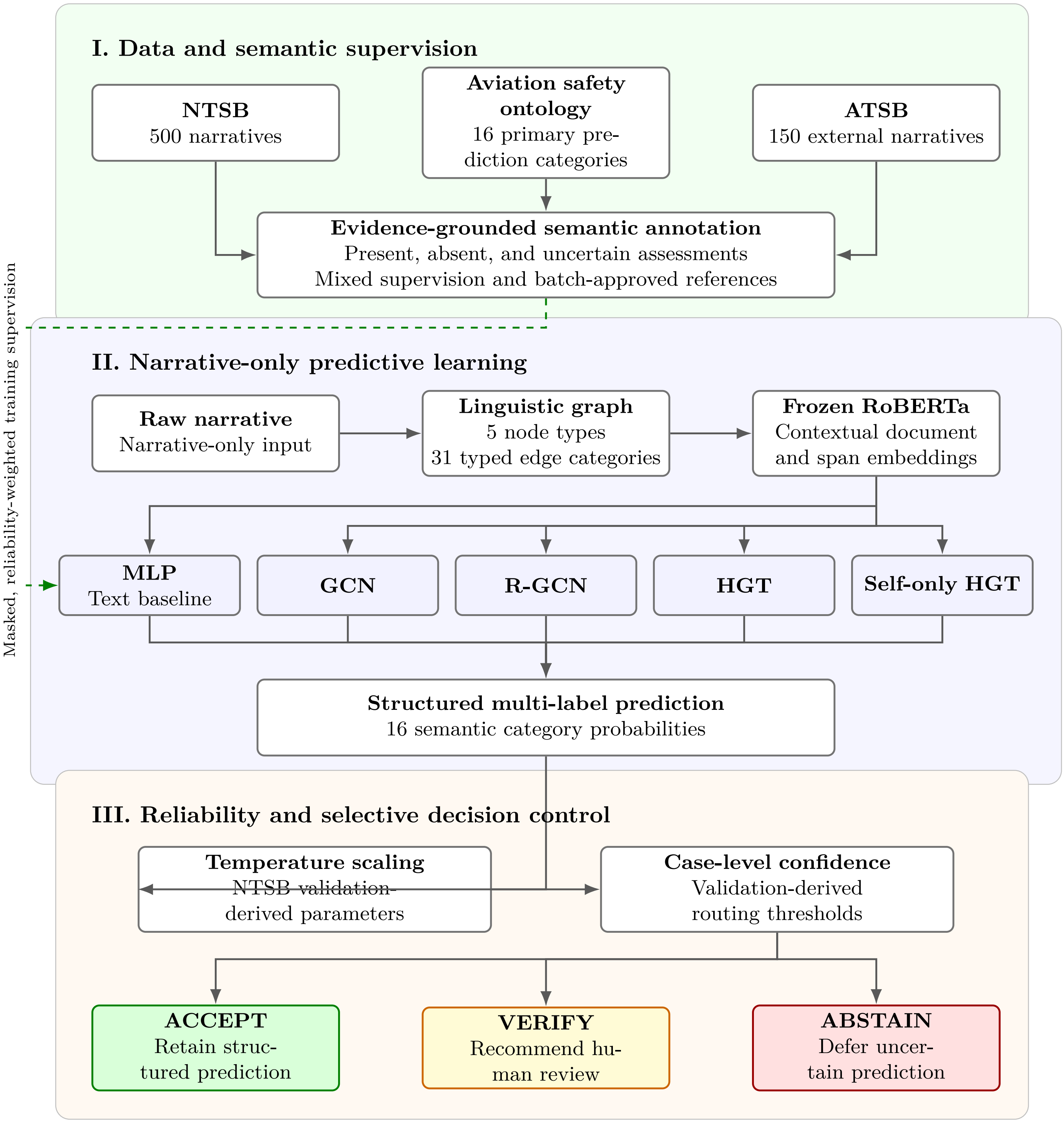
\begin{figure*}[htbp]
\centering
\resizebox{\textwidth}{!}{%
\begin{tikzpicture}[
    font=\small,
    >=Latex,
    block/.style={
        rectangle,
        rounded corners=3pt,
        draw=black!55,
        thick,
        align=center,
        minimum height=1.15cm,
        text width=3.5cm,
        fill=white
    },
    wideblock/.style={
        block,
        text width=8.5cm
    },
    model/.style={
        block,
        text width=2.5cm,
        minimum height=0.9cm,
        fill=blue!5
    },
    arrow/.style={
        ->,
        thick,
        draw=black!65
    },
    stage/.style={
        rectangle,
        rounded corners=6pt,
        draw=black!25,
        inner sep=12pt
    }
]

\node[block] (ntsb) at (-5,0)
{\textbf{NTSB}\\500 narratives};

\node[block] (ontology) at (0,0)
{\textbf{Aviation safety ontology}\\16 primary prediction categories};

\node[block] (atsb) at (5,0)
{\textbf{ATSB}\\150 external narratives};

\node[wideblock] (annotation) at (0,-2)
{\textbf{Evidence-grounded semantic annotation}\\
Present, absent, and uncertain assessments\\
Mixed supervision and batch-approved references};

\draw[arrow] (ntsb.south) |- (annotation.west);
\draw[arrow] (ontology.south) -- (annotation.north);
\draw[arrow] (atsb.south) |- (annotation.east);

\node[font=\bfseries,anchor=west]
(stage1title) at (-7,1.1)
{I. Data and semantic supervision};

\node[block] (raw) at (-5,-4.7)
{\textbf{Raw narrative}\\Narrative-only input};

\node[block] (graph) at (0,-4.7)
{\textbf{Linguistic graph}\\5 node types\\31 typed edge categories};

\node[block] (encoder) at (5,-4.7)
{\textbf{Frozen RoBERTa}\\Contextual document and span embeddings};

\draw[arrow] (raw.east) -- (graph.west);
\draw[arrow] (graph.east) -- (encoder.west);

\node[model] (mlp) at (-6,-7)
{\textbf{MLP}\\Text baseline};

\node[model] (gcn) at (-3,-7)
{\textbf{GCN}};

\node[model] (rgcn) at (0,-7)
{\textbf{R-GCN}};

\node[model] (hgt) at (3,-7)
{\textbf{HGT}};

\node[model] (self) at (6,-7)
{\textbf{Self-only HGT}};

\draw[arrow] (encoder.south) -- (5,-5.8)
    -| (mlp.north);

\foreach \m in {gcn,rgcn,hgt,self}{
    \draw[arrow] (encoder.south) -- (5,-6.1)
        -| (\m.north);
}

\node[wideblock] (prediction) at (0,-9)
{\textbf{Structured multi-label prediction}\\
16 semantic category probabilities};

\foreach \m in {mlp,gcn,rgcn,hgt,self}{
    \draw[arrow] (\m.south) -- ++(0,-0.4)
        -| (prediction.north);
}

\node[font=\bfseries,anchor=west]
(stage2title) at (-7,-3.65)
{II. Narrative-only predictive learning};

\draw[->,thick,dashed,draw=green!50!black]
(annotation.south) -- (0,-3.1)
-- (-8.1,-3.1) -- (-8.1,-7)
-- (mlp.west);

\node[font=\scriptsize,align=center,
      rotate=90,fill=white]
at (-8.1,-5.1)
{Masked, reliability-weighted training supervision};

\node[block,text width=5.1cm]
(calibration) at (-3.5,-11.6)
{\textbf{Temperature scaling}\\
NTSB validation-derived parameters};

\node[block,text width=5.1cm]
(confidence) at (3.5,-11.6)
{\textbf{Case-level confidence}\\
Validation-derived routing thresholds};

\draw[arrow] (prediction.south)
    |- (calibration.west);

\draw[arrow] (calibration.east)
    -- (confidence.west);

\node[block,fill=green!15,draw=green!50!black]
(accept) at (-5,-14)
{\textbf{ACCEPT}\\Retain structured prediction};

\node[block,fill=yellow!20,draw=orange!80!black]
(verify) at (0,-14)
{\textbf{VERIFY}\\Recommend human review};

\node[block,fill=red!12,draw=red!60!black]
(abstain) at (5,-14)
{\textbf{ABSTAIN}\\Defer uncertain prediction};

\foreach \a in {accept,verify,abstain}{
    \draw[arrow] (confidence.south)
        -- ++(0,-0.4) -| (\a.north);
}

\node[font=\bfseries,anchor=west]
(stage3title) at (-7,-10.5)
{III. Reliability and selective decision control};

\begin{scope}[on background layer]

\node[stage,fill=green!5,
fit=(ntsb)(ontology)(atsb)(annotation)(stage1title)] {};

\node[stage,fill=blue!4,
fit=(raw)(graph)(encoder)(mlp)(gcn)(rgcn)(hgt)
(self)(prediction)(stage2title)] {};

\node[stage,fill=orange!5,
fit=(calibration)(confidence)(accept)(verify)
(abstain)(stage3title)] {};

\end{scope}

\end{tikzpicture}%
}
\caption{Overall methodological framework integrating
ontology-defined semantic supervision, narrative-specific
linguistic graphs, contextual Transformer representations,
comparative predictive architectures, probability calibration,
and confidence-based selective decision control.
The predictive models and calibration parameters are developed
using NTSB data, while ATSB narratives are reserved for external
evaluation. The verify and abstain actions designate potential
human-review and deferral pathways rather than experimentally
demonstrated human interventions.}
\label{fig:overall_framework}
\end{figure*}

The proposed framework integrates ontology-defined semantic prediction, contextual language representation, graph learning, probability calibration, and confidence-based selective decision-making for retrospective aviation safety analysis. As illustrated in Fig.~\ref{fig:overall_framework}, the framework comprises six interconnected stages: semantic target definition, benchmark construction and annotation, contextual and linguistic graph representation, comparative predictive learning, probability calibration, and confidence-based routing for human oversight.

The prediction task is formulated as occurrence-level multi-label classification, in which each architecture estimates whether predefined safety concept and relation categories are supported by the input narrative. The domain ontology defines the semantic prediction space, whereas narrative-derived linguistic graphs provide the computational structure for graph learning. Reference annotations are used for supervision and evaluation rather than graph construction, thereby maintaining separation between predictive inputs and reference information.

The framework evaluates predictive performance, architectural complexity, probabilistic reliability, and selective decision behaviour across NTSB and ATSB narratives. Its decision mechanism implements predefined acceptance, verification, and abstention actions to prioritise human oversight without performing autonomous accident investigation or operational intervention.

\subsection{Datasets, Ontology and Semantic Annotation}
\label{subsec:data_sources}

\subsubsection{Benchmark Construction}

The development corpus comprised NTSB aviation accident and incident investigation records covering the period from 2000 to 2020. Following eligibility screening, the original corpus contained 7,215 occurrences partitioned into 5,050 training, 1,082 validation, and 1,083 test occurrences. A deterministic sampling procedure preserving the original partition assignments was subsequently employed to construct a 500-narrative benchmark comprising 300 training, 100 validation, and 100 test narratives. Candidate selection incorporated occurrence identifier checks, exact and near-duplicate screening, preliminary cross-project provenance assessment, and narrative-length stratification. Only the \texttt{analysisNarrative} field was supplied to the predictive architectures, excluding probable-cause statements and structured occurrence metadata.

The expanded training partition contained 98 previously annotated occurrences and 202 newly selected occurrences, while the validation partition comprised 21 previously annotated and 79 newly selected occurrences. The test partition consisted entirely of 100 newly selected occurrences from the original test population. Previously annotated narratives were reprocessed under the revised narrative-only annotation protocol rather than inheriting historical annotations. Although these procedures reduced identifiable duplication and provenance concerns, the broader cross-project provenance assessment remained incomplete.

External evaluation employed ATSB general aviation occurrence narratives obtained from a source collection containing 26,262 records corresponding to 25,307 unique occurrences. Following occurrence-level consolidation and eligibility screening, 150 narratives were selected through stratified sampling, comprising 50 accidents, 50 incidents, and 50 serious incidents. Narrative length was incorporated into the sampling procedure, resulting in a mean length of 103.47 words and a median of 66 words. Only the \texttt{Summary} field was used as predictive input. ATSB narratives were excluded from model training, calibration parameter estimation, and confidence threshold selection. The balanced external sample was designed for comparative evaluation rather than estimation of population-level occurrence prevalence.

Table~\ref{tab:benchmark_composition} summarises the combined benchmark and the reduced researcher-batch-approved reference population.

\begin{table}[htbp]
\centering
\caption{Composition of the experimental benchmark and batch-approved reference population.}
\label{tab:benchmark_composition}
\small
\begin{tabular}{llrr}
\toprule
Dataset & Partition & Narratives & Reference subset \\
\midrule
NTSB & Training   & 300 & -- \\
NTSB & Validation & 100 & 20 \\
NTSB & Test       & 100 & 30 \\
ATSB & External   & 150 & 50 \\
\midrule
\multicolumn{2}{l}{Total} & 650 & 100 \\
\bottomrule
\end{tabular}
\end{table}

\subsubsection{Ontology-Defined Semantic Prediction}
\label{subsec:aviation_ontology}

The frozen aviation safety ontology (Version 2.1) comprises 11 concept categories and eight directed relation categories representing heterogeneous safety information. Three structural categories, namely occurrence (OCC), \texttt{HAS\_ENTITY}, and \texttt{INVOLVES\_AIRCRAFT}, were excluded from the primary prediction task because they predominantly describe structural organisation rather than discriminative semantic information. The resulting prediction space comprises ten concept categories and six relation categories, as summarised in Table~\ref{tab:semantic_categories}.

\begin{table*}[htbp]
\centering
\caption{Ontology-defined semantic categories used for occurrence-level prediction.}
\label{tab:semantic_categories}
\small
\begin{tabular}{lll}
\toprule
Type & Category & Semantic interpretation \\
\midrule
Concept & AIR & Aircraft identity, type, configuration, or documented aircraft context \\
Concept & PHASE & Explicitly documented phase of flight or ground operation \\
Concept & HUM & Safety-relevant human actions, decisions, or errors \\
Concept & OPS & Operational activities, manoeuvres, and task execution \\
Concept & TECH & Technical malfunction, failure, degradation, or abnormal modification \\
Concept & ENV & Environmental conditions and natural or ground-related obstacles \\
Concept & PROC & Explicitly documented procedures, instructions, or requirements \\
Concept & STATE & Observable aircraft, flight, or system conditions \\
Concept & HAZ & Unsafe events, hazardous transitions, or occurrence sequences \\
Concept & CONS & Explicitly documented physical damage, injury, or other physical consequences \\
\midrule
Relation & \texttt{CAUSED} & Supported direct causal or initiating mechanism \\
Relation & \texttt{CONTRIBUTED\_TO} & Supported material contribution to an event or condition \\
Relation & \texttt{RESULTED\_IN} & Supported downstream operational or physical progression \\
Relation & \texttt{PRECEDED} & Explicit temporal ordering between safety-relevant events or states \\
Relation & \texttt{VIOLATED\_PROCEDURE} & Explicit noncompliance with an established procedure \\
Relation & \texttt{OCCURRED\_DURING} & Association between an event and a documented operational phase \\
\bottomrule
\end{tabular}
\end{table*}

Let $x_i$ denote the narrative associated with occurrence $i$, and let $K=16$ denote the number of semantic prediction categories. Each narrative is associated with a reference annotation vector

\begin{equation}
\mathbf{z}_i=(z_{i1},z_{i2},\ldots,z_{iK}),
\end{equation}

where $z_{ik}\in\{1,0,-1\}$ represents the present, absent, or uncertain annotation state, respectively. A present assessment indicates that the narrative supports the semantic category, an absent assessment indicates that the category is not established by the available narrative, and an uncertain assessment indicates insufficient or ambiguous evidence.

The predictive architectures estimate a probability vector

\begin{equation}
\hat{\mathbf{p}}_i=f_{\theta}(x_i)
\in[0,1]^K,
\end{equation}

where $\hat{p}_{ik}$ represents the estimated probability that category $k$ is supported by narrative $i$. Binary predictions are obtained using a fixed classification threshold of 0.5. Uncertain reference assessments are excluded from binary supervision and evaluation through explicit masking.

The prediction task concerns the presence of semantic categories at the occurrence level rather than the identification of individual entity spans or directed relation endpoints. Consequently, the predicted relation categories indicate whether the corresponding semantic relationship is supported somewhere within the narrative and do not constitute reconstructed occurrence-specific causal graphs.

\subsubsection{Evidence-Grounded Annotation and Mixed Supervision}
\label{subsec:annotation_protocol}

The narrative-only annotation protocol required semantic assessments to be grounded exclusively in the supplied narrative. Present and uncertain assessments were associated with one to three supporting evidence identifiers, whereas absent assessments contained no evidence identifiers. The protocol established explicit semantic boundaries between technical abnormalities and downstream damage, temporal precedence and causation, documented contributing factors and unsupported hypotheses, and hazardous events and physical consequences. The complete category definitions and annotation boundary rules are provided in the supplementary material.

Protocol development employed 20 NTSB training narratives distributed across four narrative-length groups. AI-assisted annotation adjudication and explicit researcher batch approval produced 320 category-level assessments, comprising 217 present, 80 absent, and 23 uncertain assessments. The annotation protocol was subsequently frozen before expanded annotation generation.

Qwen3-8B was employed to generate candidate annotations using the frozen semantic definitions and evidence requirements. The annotation model was executed using four-bit NormalFloat quantisation, double quantisation, and half-precision computation. The principal production configuration employed greedy decoding, a maximum generation length of 768 tokens, and disabled extended reasoning output. Generated assessments were subjected to structural checks concerning category completeness, semantic state validity, evidence identifiers, and protocol dependencies.

The training population combined the 20 researcher-batch-approved pilot narratives with 280 automatically annotated narratives. Of the 4,800 possible category-level assessments, 3,922 were retained for supervised learning, comprising 297 batch-approved assessments and 3,625 weak-supervision assessments. The remaining 878 assessments were masked because of uncertainty or applicable structural reliability restrictions. Batch-approved assessments received a supervision weight of 1.0, whereas weak-supervision assessments received a weight of 0.5. These weights represent predefined optimisation heuristics rather than calibrated estimates of annotation correctness.

Candidate reference annotations were also generated for the 100 NTSB validation, 100 NTSB test, and 150 ATSB external narratives. These annotations were initially retained as unverified AI reference proposals. Following preliminary AI-reference evaluation, a reduced population of 100 narratives was established for AI-assisted annotation adjudication and explicit researcher batch approval. The reduced population comprised 20 NTSB validation, 30 NTSB test, and 50 ATSB external narratives, with the latter two groups forming the principal held-out reference evaluation populations. Test and external reference selection employed deterministic identifier-based sampling without using individual model predictions as selection criteria.

The resulting reference register was locked before recalculation of the reference-based evaluation metrics. Nevertheless, researcher batch approval and structural integrity checks do not establish independent expert-level semantic correctness. Furthermore, the use of the same annotation model for weak supervision and reference proposal generation introduces potential shared annotation-model biases. Accordingly, the reduced reference evaluation is interpreted as an exploratory assessment of reference sensitivity rather than a prospectively registered confirmatory evaluation. Detailed annotation protocols, provenance information, and supplementary AI-reference results are provided in the accompanying supplementary material.

\subsection{Contextual and Linguistic Graph Representations}
\label{subsec:narrative_graph_construction}

\subsubsection{Narrative-Specific Graph Construction}

Each aviation occurrence narrative was transformed into a heterogeneous linguistic graph using a deterministic construction procedure based on the spaCy English language processing pipeline (\texttt{en\_core\_web\_sm}, Version 3.8.0). The resulting graph is formally represented as

\begin{equation}
G_i=(V_i,E_i,\phi,\psi),
\end{equation}

where $V_i$ and $E_i$ denote the node and edge sets associated with narrative $x_i$, respectively, while $\phi:V_i\rightarrow\mathcal{T}_V$ and $\psi:E_i\rightarrow\mathcal{T}_E$ assign node and edge types.

The node-type space $\mathcal{T}_V$ comprises five linguistic categories: occurrence, sentence, entity, action, and modifier. The occurrence node provides a narrative-level structural anchor, sentence nodes preserve local textual context, entity nodes represent identified linguistic entities, action nodes capture verbal expressions, and modifier nodes represent descriptive and contextual information. Graph connectivity incorporates structural associations and linguistic dependencies, together with reverse edges and self-connections, resulting in a fixed schema of 31 typed edge configurations.

Importantly, the linguistic graph is constructed exclusively from the input narrative rather than from reference annotations, probable-cause statements, or manually established causal relationships. The graph therefore represents computational linguistic structure, while the aviation safety ontology independently defines the semantic prediction targets. This separation prevents reference semantic labels from being directly encoded into the predictive graph.

The graph construction procedure was applied consistently to all 650 narratives without dataset-specific schema adaptation. As reported in Table~\ref{tab:graph_statistics}, the resulting representation comprises 55,101 nodes and 263,269 edges across the two reporting environments.

\begin{table}[htbp]
\centering
\caption{Statistics of the narrative-derived linguistic graphs.}
\label{tab:graph_statistics}
\small
\begin{tabular}{lrrr}
\toprule
Characteristic & NTSB & ATSB & Total \\
\midrule
Narratives & 500 & 150 & 650 \\
Nodes & 46,712 & 8,389 & 55,101 \\
Edges & 223,244 & 40,025 & 263,269 \\
Node types & 5 & 5 & 5 \\
Edge configurations & 31 & 31 & 31 \\
\bottomrule
\end{tabular}
\end{table}

\subsubsection{Contextual Transformer Representations}
\label{subsec:contextual_representation}

Contextual representations were obtained using the pretrained RoBERTa-base encoder \citep{liu2019roberta}, whose parameters remained frozen throughout downstream model development. The encoder produces 768-dimensional contextual token representations, enabling the comparative architectures to operate on a common semantic representation without introducing differences arising from language model fine-tuning.

Narratives exceeding the encoder's maximum sequence length were processed using overlapping windows of up to 512 tokens with a stride of 128 tokens. Representations associated with overlapping textual regions were consolidated to avoid repeated contributions during pooling. Across the combined benchmark, contextual encoding required 681 processing windows.

Let $\mathbf{h}_{it}\in\mathbb{R}^{768}$ denote the contextual representation associated with token $t$ in narrative $i$. The document-level representation is obtained through mean pooling over the valid narrative tokens:

\begin{equation}
\mathbf{d}_i=\frac{1}{L_i}
\sum_{t=1}^{L_i}\mathbf{h}_{it},
\end{equation}

where $L_i$ denotes the number of valid narrative tokens. For each linguistic node $v\in V_i$, the corresponding contextual feature vector is obtained by pooling the representations of tokens associated with its textual span:

\begin{equation}
\mathbf{x}_v=\frac{1}{|\mathcal{S}_v|}
\sum_{t\in\mathcal{S}_v}\mathbf{h}_{it},
\end{equation}

where $\mathcal{S}_v$ denotes the set of tokens associated with node $v$. The occurrence anchor is represented using the contextual document embedding $\mathbf{d}_i$.

The resulting node feature matrix is expressed as

\begin{equation}
\mathbf{X}_i\in\mathbb{R}^{|V_i|\times768}.
\end{equation}

The text-only architecture operates directly on $\mathbf{d}_i$, whereas the graph-based architectures operate on $(G_i,\mathbf{X}_i)$. All contextual features were computed before downstream training and retained unchanged throughout comparative evaluation. No reference annotation information was incorporated into contextual feature extraction.

\subsection{Comparative Predictive Architectures and Training}
\label{subsec:comparative_architectures}

\subsubsection{Comparative Learning Architectures}

Five predictive architectures were evaluated to investigate the contribution of linguistic graph structure beyond contextual document representations. All configurations employed the same frozen RoBERTa encoder, semantic prediction categories, training population, supervision masks, and evaluation protocol.

The RoBERTa--MLP configuration provides a text-only baseline in which the contextual document embedding is projected into a 64-dimensional hidden representation before multi-label prediction. This configuration does not employ graph connectivity or message passing.

The RoBERTa--GCN configuration incorporates two graph convolutional layers following the formulation of Kipf and Welling~\citep{kipf2017semi}. Linguistic graph connectivity is retained, but node and edge categories are not explicitly distinguished during message passing. This configuration evaluates whether homogeneous structural propagation provides additional predictive information beyond contextual document representations.

The RoBERTa--R-GCN configuration employs two relational graph convolutional layers following Schlichtkrull et al.~\citep{schlichtkrull2018modeling}. Relation-specific transformations distinguish the 31 typed linguistic edge configurations, with four basis transformations employed to control parameter complexity.

The RoBERTa--HGT configuration incorporates two heterogeneous graph transformer layers following 	Hu et al.~\citep{hu2020heterogeneous}. Node-type-specific input projections and heterogeneous attention mechanisms enable the model to distinguish linguistic node and edge configurations during message passing. Each heterogeneous attention layer employs four attention heads.

The RoBERTa--HGT-Self configuration retains the heterogeneous architecture and its parameterisation while restricting graph connectivity to self-connections. This configuration provides a structural ablation for examining the contribution of inter-node message passing independently of changes in the nominal model parameter count.

For the graph-based architectures, the final narrative representation is obtained from the updated occurrence-anchor node after two message-passing layers:

\begin{equation}
\mathbf{h}_i^{\mathrm{graph}}
=\mathbf{h}_{v_{\mathrm{occ}}}^{(2)}.
\end{equation}

The text-only architecture instead derives its narrative representation from the projected contextual document embedding. Each configuration employs the same prediction-head design, comprising a hidden transformation followed by a category-specific output layer. The resulting probabilities are expressed as

\begin{equation}
\hat{\mathbf{p}}_i=
\sigma\left(g_{\theta}(\mathbf{h}_i)\right),
\end{equation}

where $g_{\theta}$ denotes the trainable prediction head and $\sigma$ denotes the element-wise sigmoid function. Independent sigmoid outputs allow multiple semantic categories to be predicted simultaneously without imposing mutual exclusivity.

Table~\ref{tab:architecture_complexity} summarises the comparative architectures and their trainable parameter counts.

\begin{table*}[htbp]
\centering
\caption{Comparative predictive architectures and their experimental purposes. Parameter counts exclude the frozen contextual encoder.}
\label{tab:architecture_complexity}
\small
\begin{tabular}{llrl}
\toprule
Architecture & Representation mechanism & Parameters & Experimental purpose \\
\midrule
RoBERTa--MLP & Contextual document embedding & 54,416 & Text-only baseline \\
RoBERTa--GCN & Homogeneous graph propagation & 62,736 & Structural connectivity \\
RoBERTa--R-GCN & Relation-specific propagation & 95,752 & Typed linguistic relations \\
RoBERTa--HGT & Heterogeneous graph attention & 544,914 & Heterogeneous message passing \\
RoBERTa--HGT-Self & Self-connections only & 544,914 & Structural ablation \\
\bottomrule
\end{tabular}
\end{table*}

Although the architectures share a common contextual encoder and prediction formulation, their trainable parameter counts differ. Comparisons across the architectural families therefore assess alternative predictive configurations rather than strictly parameter-matched models. The full and self-only HGT configurations provide a more directly controlled comparison because they retain identical nominal parameter counts while differing in inter-node connectivity.

\subsubsection{Masked and Source-Weighted Learning Objective}
\label{subsec:training_objective}

The mixed-supervision annotation strategy requires the learning objective to distinguish assessable semantic labels from uncertain or structurally unreliable assessments. Let $m_{ik}\in\{0,1\}$ denote the supervision mask associated with category $k$ in narrative $i$, where $m_{ik}=1$ indicates that the assessment is eligible for supervised learning. Uncertain assessments and structurally excluded annotations receive $m_{ik}=0$.

A source-dependent supervision weight $\omega_{ik}$ is additionally assigned to distinguish researcher-batch-approved pilot annotations from automatically generated weak-supervision annotations:

\begin{equation}
\omega_{ik}=
\begin{cases}
1.0, & \text{batch-approved supervision},\\
0.5, & \text{weak supervision}.
\end{cases}
\end{equation}

The effective supervision weight is defined as

\begin{equation}
w_{ik}=m_{ik}\omega_{ik}.
\end{equation}

For assessable annotations, the binary target $y_{ik}\in\{0,1\}$ indicates whether the corresponding semantic category is supported by the narrative. Model optimisation employs masked and source-weighted binary cross-entropy (BCE):

\begin{equation}
\mathcal{L}=
\frac{
\sum_{i=1}^{B}\sum_{k=1}^{K}
w_{ik}\ell_{ik}
}{
\sum_{i=1}^{B}\sum_{k=1}^{K}w_{ik}
},
\end{equation}

where $B$ denotes the number of narratives in the training batch and

\begin{equation}
\ell_{ik}=
-y_{ik}\log\hat{p}_{ik}
-(1-y_{ik})\log(1-\hat{p}_{ik}).
\end{equation}

This formulation prevents masked assessments from contributing to the optimisation objective while assigning greater relative influence to batch-approved supervision. The weighting scheme represents a predefined training heuristic rather than an independently estimated measure of annotation reliability.

\subsubsection{Training Configuration}
\label{subsec:training_configuration}

The graph-based predictive architectures were implemented using the PyTorch Geometric framework \citep{fey2019fast}. All downstream architectures were trained for 20 epochs using the AdamW optimiser, a learning rate of $10^{-3}$, weight decay of $10^{-4}$, dropout of 0.2, and a batch size of eight narratives. Gradient clipping was applied using a maximum gradient norm of 1.0. The hidden representation dimension was fixed at 64, and all experiments employed a fixed training random seed of 42.

Model checkpoints were retained following completion of the predefined training schedule without checkpoint selection based on NTSB test or ATSB external performance. The contextual encoder remained frozen, and ATSB narratives were excluded from downstream parameter optimisation. Detailed experimental configurations and architecture specifications are provided in the supplementary material.

Because the downstream experiments employ a single training random seed, the subsequent narrative-level bootstrap analysis characterises uncertainty associated with the evaluation populations rather than variability across independent model initialisations.

\subsection{Probability Calibration and Confidence-Based Selective Prediction}
\label{subsec:predictive_calibration}

\subsubsection{Probability Calibration and External Transfer}

Temperature scaling was employed to investigate whether the probabilistic reliability of the comparative architectures could be improved without modifying their learned predictive parameters \citep{guo2017calibration}. Given the uncalibrated category-specific logit $o_{ik}$, the calibrated probability is obtained as
\begin{equation}
\tilde{p}_{ik}=\sigma\left(\frac{o_{ik}}{T}\right),
\end{equation}
where $T>0$ denotes the architecture-specific temperature parameter. Values of $T>1$ reduce probability extremity, whereas values of $T<1$ increase probability extremity. Because temperature scaling preserves the signs of the logits, binary predictions obtained using a threshold of 0.5 remain unchanged, apart from potential numerical boundary effects.

A separate temperature parameter was estimated for each architecture by minimising the masked NLL over the original 100-narrative NTSB validation population using AI-proposed reference annotations:

\begin{equation}
T^{*}=\underset{T\in[0.05,10]}{\arg\min}
\mathcal{L}_{\mathrm{NLL}}(T),
\end{equation}
where
\begin{equation}
\begin{split}
\mathcal{L}_{\mathrm{NLL}}(T)
=-\frac{1}{M_{\mathrm{val}}}
\sum_{i\in\mathcal{D}_{\mathrm{val}}}
\sum_{k=1}^{K}m_{ik}
\Big[
&y_{ik}\log\tilde{p}_{ik}\\
+&(1-y_{ik})\log(1-\tilde{p}_{ik})
\Big],
\end{split}
\end{equation}

and $M_{\mathrm{val}}$ denotes the total number of assessable validation annotations.

The estimated temperature parameters were retained unchanged during NTSB test and ATSB external evaluation, including evaluation against the subsequently locked batch-approved references. No calibration parameters were estimated from the ATSB population. This procedure evaluates the transferability of source-derived calibration rather than the effectiveness of external recalibration.

\subsubsection{Confidence-Based Selective Decision Policy}
\label{subsec:selective_prediction}

Selective prediction was implemented to investigate whether predictive confidence provides an informative signal for prioritising human oversight \citep{chow1970optimum,geifman2017selective}. Category-specific confidence is defined as the calibrated probability assigned to the predicted binary state:
\begin{equation}
c_{ik}=\max\left(\tilde{p}_{ik},1-\tilde{p}_{ik}\right).
\end{equation}

Narrative-level confidence is subsequently obtained by averaging confidence across all semantic categories:
\begin{equation}
C_i=\frac{1}{K}\sum_{k=1}^{K}c_{ik}.
\end{equation}

All 16 predicted categories contribute to the confidence calculation, irrespective of reference annotation availability. Consequently, the routing mechanism does not require access to reference labels or evaluation masks during inference.

Architecture-specific confidence thresholds were determined from the empirical distribution of narrative-level confidence within the NTSB validation population. The lower and upper thresholds correspond to the 30th and 70th percentiles, respectively:

\begin{equation}
\tau_{\mathrm{L}}=Q_{0.30}(C_{\mathrm{val}}),
\qquad
\tau_{\mathrm{H}}=Q_{0.70}(C_{\mathrm{val}}).
\end{equation}

The resulting selective decision policy assigns each narrative to one of three routing states:

\begin{equation}
a_i=
\begin{cases}
\textsc{Accept}, & C_i\geq\tau_{\mathrm{H}},\\
\textsc{Verify}, & \tau_{\mathrm{L}}\leq C_i<\tau_{\mathrm{H}},\\
\textsc{Abstain}, & C_i<\tau_{\mathrm{L}}.
\end{cases}
\end{equation}

The ACCEPT state identifies predictions retained under the implemented confidence policy, the VERIFY state identifies predictions prioritised for additional assessment, and the ABSTAIN state indicates that automated acceptance should be withheld. These thresholds represent empirical routing operating points rather than independently established aviation safety tolerances.

Both thresholds were transferred unchanged to the NTSB test and ATSB external populations. The resulting routing distributions therefore reflect changes in model confidence across reporting environments rather than adjustments to external evaluation conditions.

\subsubsection{Selective Risk and Human Oversight}

The reference-based prediction risk associated with narrative $i$ is defined as the proportion of assessable semantic categories for which the binary prediction disagrees with the reference annotation:

\begin{equation}
r_i=
\frac{
\sum_{k=1}^{K}m_{ik}
\mathbb{I}(\hat{y}_{ik}\neq y_{ik})
}{
\sum_{k=1}^{K}m_{ik}
},
\end{equation}

where $\mathbb{I}(\cdot)$ denotes the indicator function. Narratives without assessable reference categories are excluded from reference-based risk estimation.

For a routing group $a$, the corresponding mean prediction risk and routing coverage are defined as

\begin{equation}
R_a=\frac{1}{|\mathcal{I}_a|}
\sum_{i\in\mathcal{I}_a}r_i,
\qquad
\gamma_a=\frac{|\mathcal{I}_a|}{N},
\end{equation}

where $\mathcal{I}_a$ denotes the narratives assigned to routing group $a$ and $N$ denotes the evaluation population size. Risk separation is quantified through the difference between the mean risks of abstained and accepted narratives:

\begin{equation}
\Delta R=R_{\mathrm{ABSTAIN}}-R_{\mathrm{ACCEPT}}.
\end{equation}

Positive risk separation indicates that the confidence-based policy assigns narratives with higher reference disagreement to the abstention group.

Risk--coverage analysis additionally evaluates selective behaviour across alternative acceptance levels by ranking narratives according to descending confidence. For a retained subset $\mathcal{I}_{\gamma}$ corresponding to coverage $\gamma$, selective risk is expressed as

\begin{equation}
R(\gamma)=
\frac{1}{|\mathcal{I}_{\gamma}|}
\sum_{i\in\mathcal{I}_{\gamma}}r_i.
\end{equation}

The area under the risk--coverage curve (AURC) summarises selective prediction performance across coverage levels, with lower values indicating more effective prioritisation of lower-error narratives.

The implemented decision mechanism provides a bounded form of automated routing that may support prospective human supervision. However, ACCEPT does not constitute formal safety approval, while VERIFY and ABSTAIN represent recommendations for subsequent assessment rather than experimentally observed human interventions. Reference-based prediction risk must therefore be distinguished from operational aviation risk, and the routing evaluation does not establish improvements in human performance or operational safety.


\subsection{Experimental Evaluation Protocol}
\label{sec:experimental_evaluation}

\subsubsection{Research Questions and Evaluation Design}

The experimental evaluation investigates five complementary research questions concerning semantic predictive effectiveness, architectural contribution, probabilistic reliability, selective decision-making, and cross-dataset generalisation:

\begin{itemize}

    \item \textbf{RQ1:} How effectively do contextual and graph-based architectures predict ontology-defined aviation safety categories?

    \item \textbf{RQ2:} Does linguistic graph connectivity, relation-specific propagation, or heterogeneous message passing improve predictive performance beyond contextual document representations?

    \item \textbf{RQ3:} To what extent does validation-derived temperature scaling improve probabilistic reliability within and across aviation reporting environments?

    \item \textbf{RQ4:} Can confidence-based selective prediction distinguish narratives with different levels of reference-based prediction error and thereby support prioritisation of human oversight?

    \item \textbf{RQ5:} How do predictive performance, probability calibration, and selective decision behaviour change when models are transferred from NTSB to ATSB narratives without external adaptation?

\end{itemize}

The principal held-out evaluation employs the locked batch-approved reference subsets comprising 30 NTSB test and 50 ATSB external narratives. The 20 batch-approved NTSB validation narratives provide supplementary reference-based assessment, while evaluation against the original AI proposals across all 350 held-out narratives provides complementary evidence concerning large-scale computational agreement. These evaluation configurations are reported separately because they differ in reference provenance and population composition.

\subsubsection{Predictive and Probabilistic Evaluation Measures}

Predictive effectiveness was assessed using micro-averaged precision, recall, and F1, supported-category macro-F1, label accuracy, Matthews correlation coefficient (MCC), area under the precision--recall curve (AUPRC), and area under the receiver operating characteristic curve (AUROC). All reference-based measures exclude uncertain or otherwise masked semantic assessments.

Micro-averaged measures aggregate assessable binary predictions across narratives and semantic categories. Supported-category macro-F1 assigns equal importance to categories containing both positive and negative reference assessments within the corresponding evaluation population. Category-specific results and common-support comparisons provide additional insight into performance differences that may be obscured by aggregate measures.

Probabilistic reliability was evaluated using the Brier score, NLL, and ECE. The Brier score is calculated as

\begin{equation}
\mathrm{BS}=
\frac{1}{M}
\sum_{i=1}^{N}\sum_{k=1}^{K}
m_{ik}(p_{ik}-y_{ik})^2,
\end{equation}

where $M=\sum_{i,k}m_{ik}$ denotes the total number of assessable semantic annotations and $p_{ik}$ represents either the calibrated or uncalibrated probability.

ECE was computed using ten confidence bins based on the probability assigned to the predicted binary state:

\begin{equation}
\mathrm{ECE}=
\sum_{b=1}^{10}
\frac{|B_b|}{M}
\left|
\mathrm{acc}(B_b)-\mathrm{conf}(B_b)
\right|,
\end{equation}

where $B_b$ denotes the assessable predictions assigned to confidence bin $b$, while $\mathrm{acc}(B_b)$ and $\mathrm{conf}(B_b)$ denote their empirical accuracy and mean confidence, respectively. Lower Brier scores, NLL values, and ECE values indicate improved performance according to their respective probabilistic evaluation criteria.

Selective prediction was evaluated using routing coverage, mean routing-specific prediction risk, ACCEPT--ABSTAIN risk separation, risk--coverage curves, and AURC. Cross-dataset assessment retained the trained predictive architectures, temperature parameters, and confidence thresholds unchanged, enabling evaluation without external model fitting.

\subsubsection{Statistical Uncertainty and Reference Sensitivity}

Statistical uncertainty was assessed through narrative-level bootstrap resampling with replacement. Resampling complete narratives rather than individual semantic labels preserves the within-narrative dependence among category-level assessments. Percentile-based 95\% confidence intervals (CIs) were calculated for the principal predictive and selective reliability measures.

Paired bootstrap comparisons employed identical resampled narratives across architectures to estimate differences in predictive performance. The full and self-only HGT configurations were compared to investigate the contribution of inter-node heterogeneous message passing. Calibration effects were similarly assessed using paired differences between calibrated and uncalibrated predictions, while cross-dataset differences employed independent resampling of the corresponding NTSB and ATSB evaluation populations.

Reference sensitivity was investigated by comparing results obtained using the original AI-generated proposals with those obtained using the subsequently locked batch-approved reference population. Because these evaluations may differ in both reference composition and narrative selection, differences between the complete AI-reference population and the reduced batch-approved population cannot be attributed exclusively to annotation revisions.

The reported CIs characterise evaluation sampling uncertainty conditional on the fixed trained models and reference annotations. They do not incorporate variability across independent training seeds, alternative annotation decisions, or independent aviation expert assessments. Given the reduced reference population and its establishment following preliminary computational evaluation, the statistical comparisons are interpreted as exploratory rather than confirmatory evidence. Extended experimental configurations, reference provenance records, and supplementary evaluation results accompany the manuscript.

\section{Results}
\label{sec:results}

\subsection{Semantic Annotation and Reference Characteristics}
\label{subsec:results_annotation}

The locked reference population comprised 100 narratives and 1,600 semantic assessments, including 1,093 present, 412 absent, and 95 uncertain assessments. Following uncertainty masking, 1,505 assessments (94.06\%) remained eligible for binary evaluation. As summarised in Table~\ref{tab:reference_annotation_summary}, the annotation adjudication process modified 337 semantic status assignments (21.06\%) and 861 evidence assignments (53.81\%) relative to the original AI-generated proposals.

\begin{table*}[htbp]
\centering
\caption{Composition and annotation revision characteristics of the locked batch-approved reference population.}
\label{tab:reference_annotation_summary}
\small
\begin{tabular}{llrrrrrr}
\toprule
Dataset & Partition & Narratives & Assessments & Assessable & Uncertain & Status revisions & Evidence revisions \\
\midrule
NTSB & Validation & 20 & 320 & 296 & 24 & 40 & 129 \\
NTSB & Test & 30 & 480 & 447 & 33 & 111 & 316 \\
ATSB & External & 50 & 800 & 762 & 38 & 186 & 416 \\
\midrule
\multicolumn{2}{l}{Total} & 100 & 1,600 & 1,505 & 95 & 337 & 861 \\
\bottomrule
\end{tabular}
\end{table*}

Status revision rates were comparable between the NTSB test and ATSB external subsets, at 23.13\% and 23.25\%, respectively, compared with 12.50\% for the NTSB validation subset. These revisions demonstrate that the batch-approved references differ substantively from the original AI proposals, although they do not independently establish the correctness of the revised assessments.

Annotation uncertainty was concentrated in causal and contributory relation categories. Specifically, \texttt{CAUSED} and \texttt{CONTRIBUTED\_TO} accounted for 87 of the 95 uncertain assessments (91.58\%), reflecting the difficulty of establishing causal and contributory relationships exclusively from narrative evidence. Conversely, categories such as AIR and HAZ were consistently present across the locked reference population, resulting in limited discriminatory support.

The NTSB test and ATSB external subsets contained 339 and 539 positive assessments, respectively, corresponding to positive-label prevalences of 75.84\% and 70.73\%. These differences, together with the unequal category-specific reference support, motivate the complementary use of micro-averaged, supported-category macro-averaged, correlation-based, and probability-based evaluation measures.

\subsection{Overall Predictive Performance}
\label{subsec:results_predictive_performance}

Table~\ref{tab:main_model_comparison} presents the comparative predictive performance of the five architectures against the locked NTSB test and ATSB external references. The evaluation comprises 447 and 762 assessable semantic predictions per architecture, respectively.

\begin{table*}[htbp]
\centering
\caption{Comparative predictive performance against the locked batch-approved NTSB test and ATSB external references. Bold values indicate the highest performance for each metric within the corresponding dataset.}
\label{tab:main_model_comparison}
\small
\setlength{\tabcolsep}{4.5pt}
\begin{tabular}{llrrrrrrrr}
\toprule
Dataset & Model & Precision & Recall & Micro-F1 & Macro-F1 & Accuracy & MCC & AUROC & AUPRC \\
\midrule
\multirow{5}{*}{NTSB}
& MLP & 0.9340 & 0.7935 & 0.8581 & 0.5845 & 0.8009 & 0.5522 & 0.9061 & 0.9654 \\
& GCN & \textbf{0.9493} & 0.8289 & 0.8850 & \textbf{0.6313} & \textbf{0.8367} & \textbf{0.6245} & \textbf{0.9288} & \textbf{0.9759} \\
& R-GCN & 0.9402 & \textbf{0.8348} & 0.8844 & 0.6158 & 0.8345 & 0.6098 & 0.9251 & 0.9748 \\
& HGT & 0.9233 & 0.7817 & 0.8466 & 0.5722 & 0.7852 & 0.5161 & 0.8885 & 0.9626 \\
& HGT-Self & 0.9433 & \textbf{0.8348} & \textbf{0.8858} & 0.5123 & \textbf{0.8367} & 0.6172 & 0.9024 & 0.9662 \\
\midrule
\multirow{5}{*}{ATSB}
& MLP & 0.8755 & 0.7699 & 0.8193 & 0.5964 & 0.7598 & 0.4742 & 0.8697 & 0.9425 \\
& GCN & 0.8954 & 0.7941 & 0.8417 & 0.6193 & 0.7887 & 0.5362 & 0.8867 & 0.9535 \\
& R-GCN & 0.8858 & \textbf{0.8349} & \textbf{0.8596} & \textbf{0.6261} & \textbf{0.8071} & \textbf{0.5548} & \textbf{0.8932} & \textbf{0.9562} \\
& HGT & \textbf{0.8959} & 0.6865 & 0.7773 & 0.5300 & 0.7218 & 0.4508 & 0.8317 & 0.9282 \\
& HGT-Self & 0.8953 & 0.8089 & 0.8499 & 0.5575 & 0.7979 & 0.5497 & 0.8768 & 0.9476 \\
\bottomrule
\end{tabular}

\vspace{2pt}
\parbox{\textwidth}{\footnotesize
Macro-F1 is calculated over categories containing both positive and negative reference assessments within each evaluation population. The NTSB and ATSB populations contain 11 and 14 supported categories, respectively.}
\end{table*}

On the NTSB test subset, HGT-Self achieved the highest Micro-F1 of 0.8858, closely followed by GCN (0.8850) and R-GCN (0.8844). However, GCN achieved the highest supported-category Macro-F1 (0.6313), MCC (0.6245), AUROC (0.9288), and AUPRC (0.9759), indicating stronger performance across complementary evaluation dimensions. The full HGT achieved a lower Micro-F1 of 0.8466 than both the text-only baseline and the alternative graph architectures.

On the ATSB external subset, R-GCN achieved the highest Micro-F1 (0.8596), supported-category Macro-F1 (0.6261), MCC (0.5548), AUROC (0.8932), and AUPRC (0.9562). Its Micro-F1 exceeded that of the text-only baseline by approximately 4.03 percentage points. In contrast, the full HGT achieved the lowest external Micro-F1 (0.7773), primarily reflecting its comparatively low recall of 0.6865 despite achieving the highest precision.

These findings indicate that linguistic graph propagation can improve occurrence-level semantic prediction, but the benefit depends on the implemented propagation mechanism. In particular, the comparative results do not support the assumption that increasingly expressive heterogeneous architectures necessarily provide greater predictive effectiveness.

\begin{figure*}[htbp]
\centering

\begin{tikzpicture}
\begin{axis}[
    width=0.90\textwidth,
    height=7.2cm,
    ybar,
    bar width=15pt,
    ymin=0,
    ymax=1.02,
    ylabel={Micro-F1},
    symbolic x coords={
        MLP,GCN,R-GCN,HGT,HGT-Self
    },
    xtick=data,
    enlarge x limits=0.13,
    ytick={0,0.2,0.4,0.6,0.8,1.0},
    ymajorgrids=true,
    grid style={gray!20},
    axis line style={black!70},
    tick align=outside,
    tick label style={font=\small},
    label style={font=\small},
    legend style={
        at={(0.5,1.04)},
        anchor=south,
        legend columns=2,
        draw=none,
        font=\small
    },
    error bars/error bar style={
        black,
        line width=0.7pt
    },
    error bars/error mark options={
        rotate=90,
        mark size=3pt,
        line width=0.7pt
    }
]

\addplot+[
    fill=blue!55!black,
    draw=blue!55!black,
    error bars/.cd,
    y dir=both,
    y explicit
]
coordinates {
    (MLP,0.8581) += (0,0.0235) -= (0,0.0264)
    (GCN,0.8850) += (0,0.0284) -= (0,0.0320)
    (R-GCN,0.8844) += (0,0.0267) -= (0,0.0287)
    (HGT,0.8466) += (0,0.0389) -= (0,0.0453)
    (HGT-Self,0.8858) += (0,0.0261) -= (0,0.0264)
};

\addplot+[
    fill=orange!75!black,
    draw=orange!75!black,
    error bars/.cd,
    y dir=both,
    y explicit
]
coordinates {
    (MLP,0.8193) += (0,0.0271) -= (0,0.0290)
    (GCN,0.8417) += (0,0.0305) -= (0,0.0334)
    (R-GCN,0.8596) += (0,0.0261) -= (0,0.0297)
    (HGT,0.7773) += (0,0.0383) -= (0,0.0398)
    (HGT-Self,0.8499) += (0,0.0233) -= (0,0.0246)
};
\legend{NTSB test, ATSB external}
\end{axis}
\end{tikzpicture}
\caption{Comparative micro-F1 performance across the NTSB test
and ATSB external reference populations. Error bars represent
95\% percentile bootstrap confidence intervals obtained using
2,000 complete-narrative resampling replicates.}

\label{fig:main_model_performance}
\end{figure*}
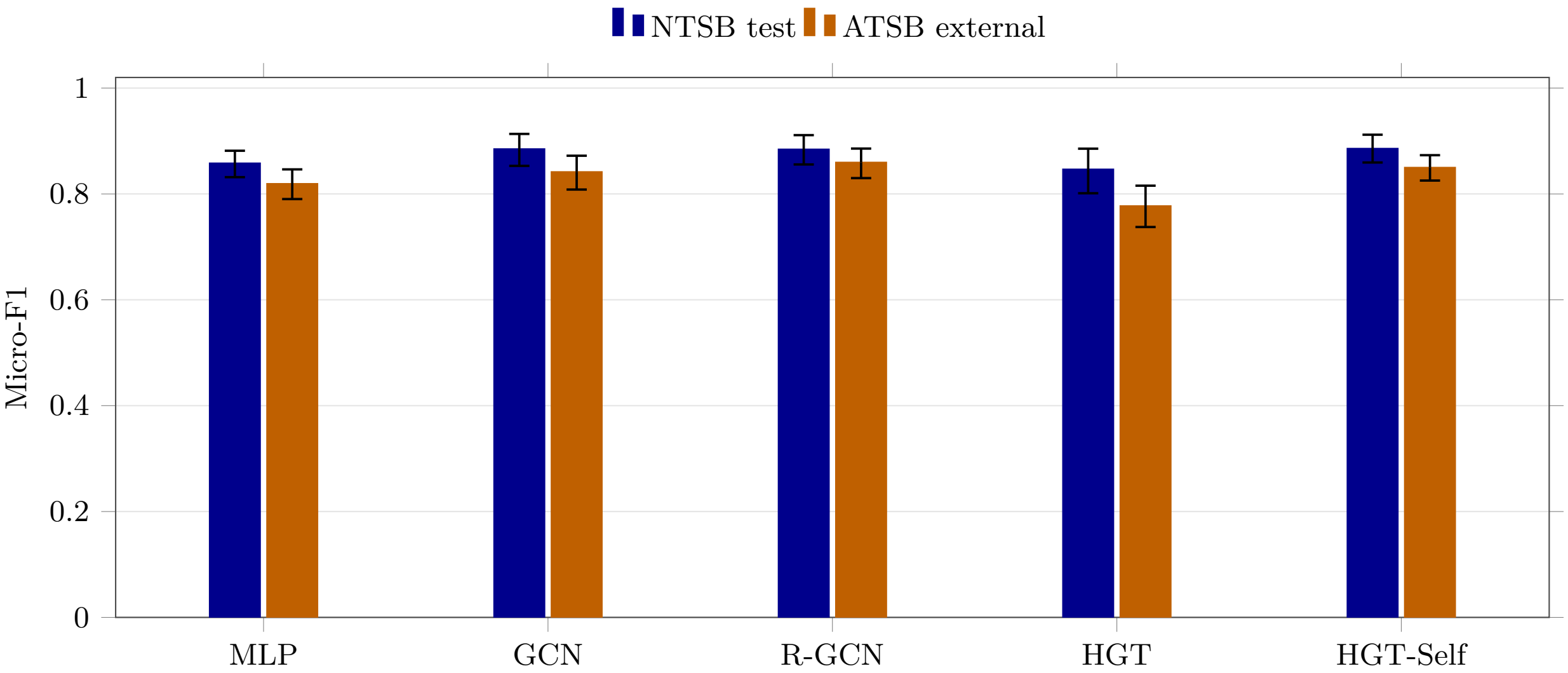

\subsection{Statistical Uncertainty in Predictive Performance}
\label{subsec:results_statistical_uncertainty}

Narrative-level bootstrap analysis using 2,000 replicates was employed to characterise uncertainty in predictive performance and architectural differences. Figure~\ref{fig:main_model_performance} presents the Micro-F1 estimates and corresponding 95\% CIs across both evaluation populations.

On the NTSB test subset, the CIs for GCN, R-GCN, and HGT-Self exhibited substantial overlap, indicating uncertainty in their relative ordering. On ATSB, R-GCN achieved a Micro-F1 of 0.8596 with a 95\% CI of [0.8299, 0.8857], whereas the full HGT achieved 0.7773 with a corresponding CI of [0.7375, 0.8156].

Paired bootstrap comparisons were subsequently employed to assess architectural differences directly using identical resampled narratives. The resulting Micro-F1 differences are presented in Table~\ref{tab:paired_model_comparisons}.

\begin{table*}[htbp]
\centering
\caption{Paired narrative-level bootstrap comparisons of Micro-F1. Positive differences favour the first architecture. All comparisons employ 2,000 bootstrap replicates.}
\label{tab:paired_model_comparisons}
\small
\begin{tabular}{llrrrc}
\toprule
Dataset & Comparison & $\Delta$ Micro-F1 & Lower 95\% CI & Upper 95\% CI & CI excludes zero \\
\midrule
\multirow{4}{*}{NTSB}
& GCN $-$ MLP & 0.0270 & 0.0158 & 0.0370 & Yes \\
& R-GCN $-$ MLP & 0.0263 & 0.0120 & 0.0405 & Yes \\
& HGT $-$ HGT-Self & -0.0391 & -0.0733 & -0.0099 & Yes \\
& R-GCN $-$ GCN & -0.0007 & -0.0135 & 0.0134 & No \\
\midrule
\multirow{4}{*}{ATSB}
& GCN $-$ MLP & 0.0223 & 0.0043 & 0.0396 & Yes \\
& R-GCN $-$ MLP & 0.0403 & 0.0213 & 0.0593 & Yes \\
& HGT $-$ HGT-Self & -0.0726 & -0.1029 & -0.0436 & Yes \\
& R-GCN $-$ GCN & 0.0179 & 0.0011 & 0.0360 & Yes \\
\bottomrule
\end{tabular}
\end{table*}

Both GCN and R-GCN achieved positive Micro-F1 differences relative to the text-only baseline across the two reporting environments, with corresponding CIs excluding zero. The R-GCN--GCN comparison did not establish a clear difference on NTSB, whereas the external comparison favoured R-GCN by 0.0179, with a CI of [0.0011, 0.0360].

The full HGT exhibited negative Micro-F1 differences relative to HGT-Self across both datasets, with CIs excluding zero. This finding provides evidence against an aggregate predictive benefit from the implemented heterogeneous inter-node message-passing mechanism under the evaluated experimental conditions.

These comparisons remain exploratory because the evaluation employs fixed trained models, a single training seed, and relatively small batch-approved reference populations established following preliminary computational evaluation. The reported CIs therefore quantify narrative-level sampling uncertainty rather than comprehensive uncertainty associated with model development or annotation provenance.

\subsection{Sensitivity to Reference Annotation}
\label{subsec:results_reference_sensitivity}

To distinguish the influence of annotation revisions from differences in evaluation population composition, a matched reference-sensitivity analysis was conducted using identical narratives and semantic categories assessable under both the original AI proposals and the batch-approved references. The matched populations comprised 414 NTSB test assessments and 724 ATSB external assessments.

\begin{table*}[htbp]
\centering
\caption{Matched reference-sensitivity analysis using identical assessable semantic prediction slots under AI-proposed and batch-approved references.}
\label{tab:reference_sensitivity}
\small
\begin{tabular}{lrrrrrr}
\toprule
& \multicolumn{3}{c}{NTSB test} & \multicolumn{3}{c}{ATSB external} \\
\cmidrule(lr){2-4}
\cmidrule(lr){5-7}
Model & AI reference & Approved & $\Delta$ F1 & AI reference & Approved & $\Delta$ F1 \\
\midrule
MLP & 0.9020 & 0.8733 & -0.0287 & 0.8385 & 0.8219 & -0.0165 \\
GCN & 0.9015 & 0.9002 & -0.0013 & 0.8278 & 0.8457 & 0.0178 \\
R-GCN & 0.9042 & 0.8993 & -0.0048 & 0.8333 & 0.8620 & 0.0287 \\
HGT & 0.8877 & 0.8635 & -0.0242 & 0.8132 & 0.7816 & -0.0317 \\
HGT-Self & 0.8873 & 0.8938 & 0.0065 & 0.8424 & 0.8480 & 0.0057 \\
\bottomrule
\end{tabular}
\end{table*}

As shown in Table~\ref{tab:reference_sensitivity}, the effect of annotation revision varied across architectures. On NTSB, GCN and R-GCN exhibited relatively small Micro-F1 changes of -0.0013 and -0.0048, respectively, whereas the text-only baseline and full HGT exhibited larger reductions. On ATSB, R-GCN achieved an increase of 0.0287, while the full HGT exhibited a reduction of 0.0317.

These findings demonstrate that comparative performance is sensitive to reference annotation decisions even when the evaluation narratives and assessable prediction slots remain unchanged. Consequently, agreement with automatically generated references should not be interpreted as independently established semantic correctness. The complete AI-reference evaluation and additional matched probability-based comparisons are reported in the supplementary material.

\subsection{Structural Ablation of Heterogeneous Message Passing}
\label{subsec:results_structural_ablation}

The contribution of heterogeneous inter-node message passing was examined by comparing the full HGT architecture with its self-only counterpart. Both configurations contain 544,914 trainable parameters and share the same contextual representation, supervision strategy, and prediction-head design, while differing in the availability of inter-node connectivity.

\begin{table*}[htbp]
\centering
\caption{Structural ablation of heterogeneous inter-node message passing. Differences are calculated as full HGT minus HGT-Self.}
\label{tab:hgt_structural_ablation}
\small
\begin{tabular}{lrrrrrr}
\toprule
& \multicolumn{3}{c}{Micro-F1} & \multicolumn{3}{c}{Supported-category Macro-F1} \\
\cmidrule(lr){2-4}
\cmidrule(lr){5-7}
Dataset & HGT & HGT-Self & $\Delta$ & HGT & HGT-Self & $\Delta$ \\
\midrule
NTSB test & 0.8466 & 0.8858 & -0.0391 & 0.5722 & 0.5123 & 0.0599 \\
ATSB external & 0.7773 & 0.8499 & -0.0726 & 0.5300 & 0.5575 & -0.0274 \\
\bottomrule
\end{tabular}
\end{table*}

As shown in Table~\ref{tab:hgt_structural_ablation}, removing inter-node message passing increased Micro-F1 by 3.91 percentage points on NTSB and 7.26 percentage points on ATSB. The paired bootstrap comparisons reported in Table~\ref{tab:paired_model_comparisons} further indicate that these differences were consistently negative for the full HGT, with corresponding 95\% CIs excluding zero.

The supported-category Macro-F1 results reveal a more nuanced architectural effect. The full HGT exceeded HGT-Self by 0.0599 on NTSB but underperformed its self-only counterpart by 0.0274 on ATSB. Thus, heterogeneous connectivity altered category-level predictive behaviour without producing a consistent aggregate advantage across reporting environments.

These findings demonstrate that the implemented heterogeneous message-passing mechanism did not provide a reliable improvement over its parameter-matched self-only counterpart. The results consequently support empirical architectural selection rather than assuming that greater structural expressiveness necessarily improves semantic prediction.

\subsection{Category-Level Predictive Performance}
\label{subsec:results_category_performance}

Category-level evaluation was conducted to investigate whether aggregate predictive performance reflects consistent effectiveness across the ontology-defined semantic prediction space. Table~\ref{tab:category_level_performance} presents the F1 scores of all five architectures across the 16 semantic categories and both held-out evaluation populations.

\begin{table*}[htbp]
\centering
\caption{Category-level F1 scores across the locked NTSB test and ATSB external reference populations. Darker shading indicates higher F1. The results include categories with single-class reference support for descriptive completeness.}
\label{tab:category_level_performance}
\scriptsize
\setlength{\tabcolsep}{3.5pt}
\renewcommand{\arraystretch}{1.25}

\begin{tabular}{lccccc|ccccc}
\toprule
& \multicolumn{5}{c}{NTSB test}
& \multicolumn{5}{c}{ATSB external} \\
\cmidrule(lr){2-6}
\cmidrule(lr){7-11}

Category & MLP & GCN & R-GCN & HGT & Self
& MLP & GCN & R-GCN & HGT & Self \\
\midrule

AIR
& \fcell{1.000} & \fcell{1.000} & \fcell{1.000} & \fcell{1.000} & \fcell{1.000}
& \fcell{1.000} & \fcell{1.000} & \fcell{1.000} & \fcell{1.000} & \fcell{1.000} \\

PHASE
& \fcell{0.964} & \fcell{0.964} & \fcell{0.982} & \fcell{0.926} & \fcell{0.983}
& \fcell{0.923} & \fcell{0.923} & \fcell{0.946} & \fcell{0.847} & \fcell{0.990} \\

HUM
& \fcell{0.982} & \fcell{0.964} & \fcell{0.982} & \fcell{0.982} & \fcell{0.982}
& \fcell{0.899} & \fcell{0.941} & \fcell{0.897} & \fcell{0.916} & \fcell{0.899} \\

OPS
& \fcell{1.000} & \fcell{0.983} & \fcell{1.000} & \fcell{0.929} & \fcell{1.000}
& \fcell{0.990} & \fcell{0.968} & \fcell{0.980} & \fcell{0.874} & \fcell{0.990} \\

TECH
& \fcell{0.800} & \fcell{1.000} & \fcell{0.909} & \fcell{0.571} & \fcell{0.000}
& \fcell{0.632} & \fcell{0.556} & \fcell{0.545} & \fcell{0.381} & \fcell{0.000} \\

ENV
& \fcell{0.357} & \fcell{0.533} & \fcell{0.429} & \fcell{0.483} & \fcell{0.000}
& \fcell{0.489} & \fcell{0.308} & \fcell{0.270} & \fcell{0.345} & \fcell{0.000} \\

PROC
& \fcell{0.000} & \fcell{0.000} & \fcell{0.000} & \fcell{0.000} & \fcell{0.000}
& \fcell{0.000} & \fcell{0.143} & \fcell{0.000} & \fcell{0.000} & \fcell{0.000} \\

STATE
& \fcell{0.983} & \fcell{1.000} & \fcell{0.983} & \fcell{0.983} & \fcell{0.983}
& \fcell{0.980} & \fcell{0.969} & \fcell{0.980} & \fcell{0.980} & \fcell{0.980} \\

HAZ
& \fcell{1.000} & \fcell{1.000} & \fcell{1.000} & \fcell{1.000} & \fcell{1.000}
& \fcell{1.000} & \fcell{1.000} & \fcell{1.000} & \fcell{1.000} & \fcell{1.000} \\

CONS
& \fcell{0.723} & \fcell{0.739} & \fcell{0.723} & \fcell{0.723} & \fcell{0.723}
& \fcell{0.611} & \fcell{0.629} & \fcell{0.620} & \fcell{0.611} & \fcell{0.611} \\

\midrule

\texttt{CAUSED}
& \fcell{0.880} & \fcell{0.880} & \fcell{0.880} & \fcell{0.833} & \fcell{0.963}
& \fcell{0.800} & \fcell{0.756} & \fcell{0.833} & \fcell{0.615} & \fcell{0.873} \\

\texttt{CONTRIBUTED\_TO}
& \fcell{0.000} & \fcell{0.000} & \fcell{0.000} & \fcell{0.000} & \fcell{0.000}
& \fcell{0.000} & \fcell{0.000} & \fcell{0.000} & \fcell{0.000} & \fcell{0.000} \\

\texttt{RESULTED\_IN}
& \fcell{0.983} & \fcell{0.983} & \fcell{1.000} & \fcell{0.947} & \fcell{1.000}
& \fcell{0.886} & \fcell{0.923} & \fcell{0.957} & \fcell{0.881} & \fcell{0.969} \\

\texttt{PRECEDED}
& \fcell{0.571} & \fcell{0.723} & \fcell{0.696} & \fcell{0.605} & \fcell{0.750}
& \fcell{0.483} & \fcell{0.750} & \fcell{0.864} & \fcell{0.456} & \fcell{0.646} \\

\texttt{VIOLATED\_PROCEDURE}
& \fcell{0.000} & \fcell{0.000} & \fcell{0.000} & \fcell{0.000} & \fcell{0.000}
& \fcell{0.000} & \fcell{0.000} & \fcell{0.000} & \fcell{0.000} & \fcell{0.000} \\

\texttt{OCCURRED\_DURING}
& \fcell{0.739} & \fcell{0.863} & \fcell{0.885} & \fcell{0.792} & \fcell{1.000}
& \fcell{0.658} & \fcell{0.805} & \fcell{0.874} & \fcell{0.515} & \fcell{0.847} \\

\bottomrule
\end{tabular}

\vspace{3pt}

\parbox{\textwidth}{\footnotesize
Self denotes HGT-Self. AIR and HAZ contain only positive reference assessments in both populations. OPS, \texttt{PRECEDED}, and \texttt{RESULTED\_IN} additionally contain only positive assessments on NTSB. Category-specific F1 scores should therefore be interpreted alongside reference support.}
\end{table*}

All architectures achieved F1 scores of 1.000 for AIR and HAZ across both reporting environments. However, these categories contained exclusively positive reference assessments, meaning that their perfect F1 scores do not establish discriminatory effectiveness. High performance was also observed for PHASE, HUM, OPS, and STATE, although several of these categories exhibited substantial positive-label prevalence.

More pronounced architectural differences emerged for TECH, ENV, \texttt{PRECEDED}, and \texttt{OCCURRED\_DURING}. On NTSB, GCN achieved F1 scores of 1.000 for TECH and 0.533 for ENV, whereas HGT-Self achieved zero F1 for both categories. The TECH result was obtained from only five positive reference assessments and should therefore be interpreted cautiously. On ATSB, R-GCN achieved the highest F1 scores for \texttt{PRECEDED} (0.864) and \texttt{OCCURRED\_DURING} (0.874), demonstrating category-specific advantages over the text-only baseline.

Nevertheless, substantial limitations remained across all architectures. Both \texttt{CONTRIBUTED\_TO} and \texttt{VIOLATED\_PROCEDURE} produced zero F1 across the two evaluation populations. PROC similarly produced zero F1 for all configurations except GCN on ATSB, which achieved 0.143. These findings reveal persistent limitations in identifying contributory relationships and procedural information under the implemented supervision and classification threshold.

The category-level results consequently demonstrate that strong aggregate predictive performance does not imply reliable coverage of all safety-relevant semantic categories. In particular, the observed weaknesses in contributory and procedural prediction reinforce the need for explicit limitations on automated acceptance and further investigation of category-sensitive supervision and selective decision policies.

\subsection{Cross-Dataset Generalisation}
\label{subsec:results_cross_dataset}

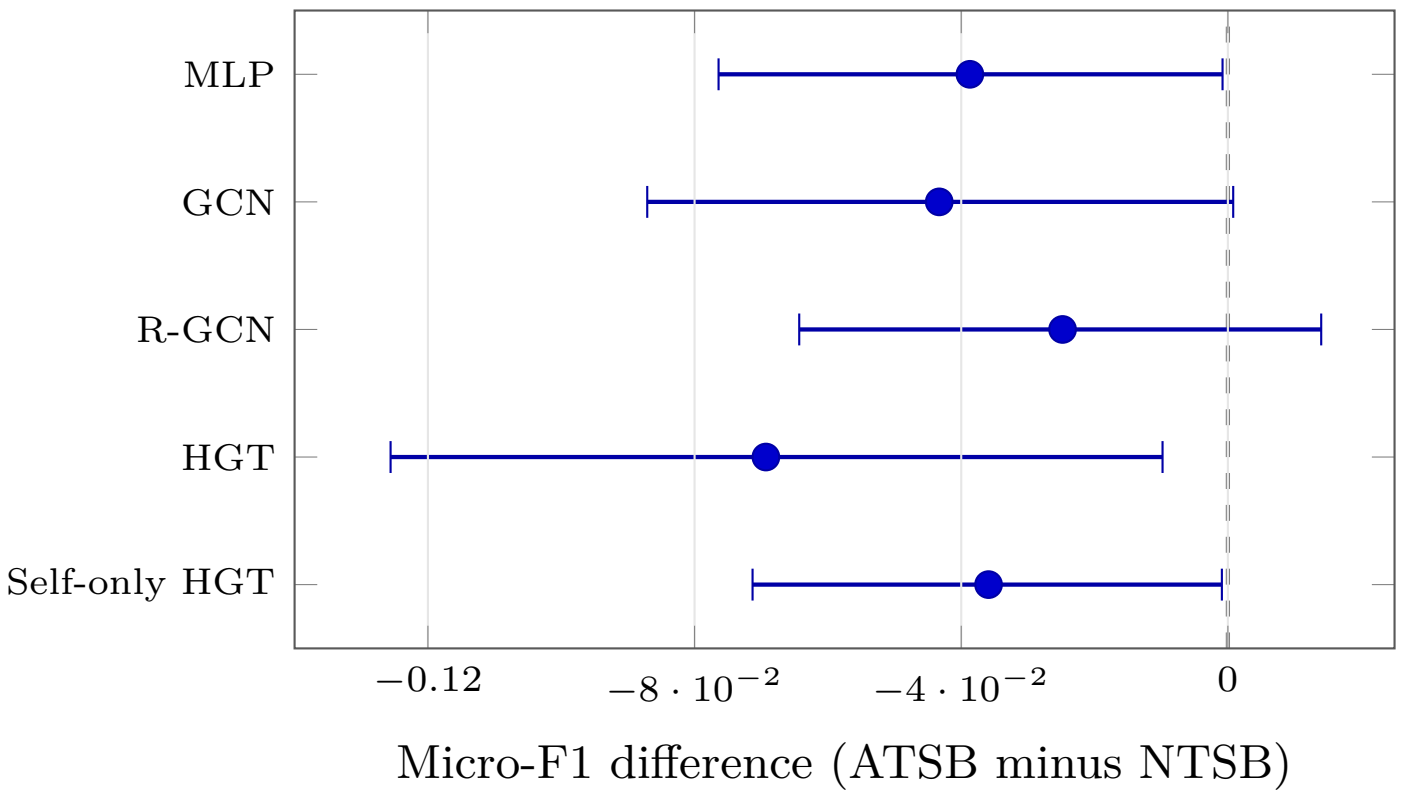
\begin{figure}[htbp]
\centering
\begin{tikzpicture}
\begin{axis}[
    width=\linewidth,
    height=5.8cm,
    xmin=-0.14,
    xmax=0.025,
    ymin=0.5,
    ymax=5.5,
    xlabel={Micro-F1 difference (ATSB minus NTSB)},
    ytick={1,2,3,4,5},
    yticklabels={Self-only HGT,HGT,R-GCN,GCN,MLP},
    xtick={-0.12,-0.08,-0.04,0},
    tick label style={font=\scriptsize},
    label style={font=\small},
    axis line style={black!65},
    xmajorgrids=true,
    grid style={gray!20},
    axis on top,
    clip=false
]

\addplot[
    gray,
    dashed,
    thick,
    forget plot
] coordinates {(0,0.5) (0,5.5)};

\addplot+[
    only marks,
    mark=*,
    mark size=2.5pt,
    blue!65!black,
    error bars/.cd,
    x dir=both,
    x explicit,
    error bar style={thick},
    error mark options={rotate=90,mark size=3pt}
] coordinates {
    (-0.0387,5) += (0.0379,0) -= (0.0377,0)
    (-0.0433,4) += (0.0441,0) -= (0.0438,0)
    (-0.0248,3) += (0.0388,0) -= (0.0395,0)
    (-0.0693,2) += (0.0595,0) -= (0.0563,0)
    (-0.0359,1) += (0.0350,0) -= (0.0354,0)
};

\end{axis}
\end{tikzpicture}
\caption{Cross-dataset Micro-F1 differences between the ATSB external evaluation and NTSB test subsets. Error bars represent narrative-level bootstrap 95\% CIs obtained from 2,000 replicates. Negative values indicate lower external predictive performance.}
\label{fig:cross_dataset_generalisation}
\end{figure}

Cross-dataset generalisation was assessed by transferring the trained NTSB architectures directly to ATSB narratives without external model adaptation. Figure~\ref{fig:cross_dataset_generalisation} presents the differences in Micro-F1 between the ATSB external and NTSB test populations, together with narrative-level bootstrap CIs.

All architectures exhibited lower Micro-F1 on ATSB. R-GCN experienced the smallest reduction of 0.0248, followed by HGT-Self (0.0359), MLP (0.0387), and GCN (0.0433). The full HGT exhibited the largest reduction of 0.0693, with a 95\% CI of [-0.1256, -0.0098].

The cross-dataset Micro-F1 differences for MLP, HGT, and HGT-Self had CIs excluding zero, whereas the corresponding intervals for GCN and R-GCN included zero. Although these findings indicate comparatively favourable external behaviour for R-GCN, they do not establish equivalence between the reporting environments or the absence of external performance degradation.

Differences in supported semantic categories complicate direct comparisons of dataset-specific Macro-F1. Accordingly, an additional analysis restricted evaluation to the 11 categories containing both positive and negative reference assessments in both populations. The corresponding results are presented in Table~\ref{tab:shared_category_generalisation}.

\begin{table}[htbp]
\centering
\caption{Macro-F1 across the 11 commonly supported semantic categories in the NTSB test and ATSB external populations.}
\label{tab:shared_category_generalisation}
\small
\begin{tabular}{lrrr}
\toprule
Model & NTSB & ATSB & $\Delta$ \\
\midrule
MLP & 0.5845 & 0.5446 & -0.0399 \\
GCN & \textbf{0.6313} & \textbf{0.5480} & -0.0832 \\
R-GCN & 0.6158 & 0.5422 & -0.0735 \\
HGT & 0.5722 & 0.4736 & -0.0986 \\
HGT-Self & 0.5123 & 0.4727 & -0.0396 \\
\bottomrule
\end{tabular}
\end{table}

The common-support analysis reveals reductions in Macro-F1 for all architectures, including configurations whose dataset-specific Macro-F1 increased on ATSB. GCN achieved the highest common-support Macro-F1 in both reporting environments, whereas R-GCN retained the highest external Micro-F1. The distinction indicates that conclusions concerning external generalisation depend partly on whether performance is aggregated across individual semantic predictions or equally across supported categories.

Overall, the cross-dataset evaluation demonstrates that the predictive architectures retain useful semantic prediction capability in the external reporting environment, but their performance is not invariant across datasets. Differences in reporting conventions, narrative characteristics, semantic category prevalence, and reference composition may contribute to the observed reductions. The present evaluation does not isolate the individual effects of these factors.

\subsection{Probability Calibration and Calibration Transfer}
\label{subsec:results_calibration}

Table~\ref{tab:calibration_transfer} presents the probabilistic reliability of the comparative architectures before and after temperature scaling. All temperature parameters were estimated using the original NTSB validation population and transferred unchanged to the NTSB test and ATSB external populations.

\begin{table*}[htbp]
\centering
\caption{Probabilistic reliability before and after temperature scaling across the locked NTSB test and ATSB external reference populations. Bold values indicate the lowest calibrated value for each metric within the corresponding dataset.}
\label{tab:calibration_transfer}
\small
\setlength{\tabcolsep}{5pt}
\begin{tabular}{llrrrrrr}
\toprule
& & \multicolumn{2}{c}{Brier score}
& \multicolumn{2}{c}{NLL}
& \multicolumn{2}{c}{ECE} \\
\cmidrule(lr){3-4}
\cmidrule(lr){5-6}
\cmidrule(lr){7-8}
Dataset & Model & Uncal. & Cal. & Uncal. & Cal. & Uncal. & Cal. \\
\midrule

\multirow{5}{*}{NTSB}
& MLP & 0.1385 & 0.1436 & 0.4215 & 0.4502 & 0.0533 & 0.0760 \\
& GCN & 0.1162 & 0.1149 & 0.3539 & 0.3487 & 0.0504 & 0.0417 \\
& R-GCN & 0.1193 & \textbf{0.1120} & 0.3719 & \textbf{0.3382} & 0.0695 & \textbf{0.0364} \\
& HGT & 0.1465 & 0.1460 & 0.4326 & 0.4308 & 0.0634 & 0.0632 \\
& HGT-Self & 0.1200 & 0.1197 & 0.4110 & 0.4253 & 0.0580 & 0.0468 \\

\midrule

\multirow{5}{*}{ATSB}
& MLP & 0.1554 & 0.1610 & 0.4642 & 0.4917 & 0.0605 & 0.0881 \\
& GCN & 0.1403 & 0.1389 & 0.4305 & 0.4234 & 0.0566 & 0.0462 \\
& R-GCN & 0.1325 & \textbf{0.1265} & 0.4190 & \textbf{0.3857} & 0.0713 & 0.0263 \\
& HGT & 0.1867 & 0.1861 & 0.5461 & 0.5432 & 0.1083 & 0.1063 \\
& HGT-Self & 0.1366 & 0.1365 & 0.4272 & 0.4323 & 0.0344 & \textbf{0.0207} \\

\bottomrule
\end{tabular}
\end{table*}

Temperature scaling improved all three probabilistic evaluation measures for GCN, R-GCN, and HGT across both reporting environments. R-GCN exhibited the largest reductions in Brier score, decreasing from 0.1193 to 0.1120 on NTSB and from 0.1325 to 0.1265 on ATSB. Its ECE also decreased from 0.0695 to 0.0364 on NTSB and from 0.0713 to 0.0263 on ATSB. Following calibration, R-GCN achieved the lowest Brier score and NLL across both evaluation populations.

Conversely, temperature scaling deteriorated all three probabilistic measures for the text-only MLP configuration. Its Brier score increased from 0.1385 to 0.1436 on NTSB and from 0.1554 to 0.1610 on ATSB. HGT-Self exhibited mixed calibration behaviour, with reductions in Brier score and ECE but increases in NLL across both populations.

\begin{figure*}[htbp]
\centering
\begin{tikzpicture}
\begin{axis}[
    width=0.85\textwidth,
    height=6.5cm,
    xmin=-0.0135,
    xmax=0.009,
    ymin=0.5,
    ymax=5.5,
    xlabel={Change in Brier score (calibrated minus uncalibrated)},
    ytick={1,2,3,4,5},
    yticklabels={HGT-Self,HGT,R-GCN,GCN,MLP},
    xtick={-0.012,-0.008,-0.004,0,0.004,0.008},
    scaled x ticks=false,
    xticklabel style={
        font=\small,
        /pgf/number format/fixed,
        /pgf/number format/precision=3
    },
    yticklabel style={font=\small},
    label style={font=\small},
    xmajorgrids=true,
    grid style={gray!20},
    axis line style={black!65},
    legend style={
        at={(0.5,1.05)},
        anchor=south,
        legend columns=2,
        draw=none,
        font=\small
    }
]

\addplot[
    gray,
    dashed,
    thick,
    forget plot
] coordinates {(0,0.5) (0,5.5)};

\addplot+[
    only marks,
    mark=*,
    mark size=2.5pt,
    blue!55!black,
    error bars/.cd,
    x dir=both,
    x explicit,
    error bar style={thick},
    error mark options={rotate=90,mark size=3pt}
] coordinates {
    (0.0051,5.13) += (0.0025,0) -= (0.0023,0)
    (-0.0013,4.13) += (0.0009,0) -= (0.0010,0)
    (-0.0074,3.13) += (0.0045,0) -= (0.0049,0)
    (-0.0004,2.13) += (0.0002,0) -= (0.0003,0)
    (-0.0002,1.13) += (0.0015,0) -= (0.0016,0)
};

\addlegendentry{NTSB test}

\addplot+[
    only marks,
    mark=square*,
    mark size=2.5pt,
    orange!75!black,
    error bars/.cd,
    x dir=both,
    x explicit,
    error bar style={thick},
    error mark options={rotate=90,mark size=3pt}
] coordinates {
    (0.0056,4.87) += (0.0020,0) -= (0.0020,0)
    (-0.0014,3.87) += (0.0008,0) -= (0.0008,0)
    (-0.0060,2.87) += (0.0029,0) -= (0.0031,0)
    (-0.0007,1.87) += (0.0002,0) -= (0.0002,0)
    (-0.0001,0.87) += (0.0010,0) -= (0.0010,0)
};

\addlegendentry{ATSB external}

\end{axis}
\end{tikzpicture}
\caption{Effect of source-derived temperature scaling on probabilistic reliability across the NTSB test and ATSB external populations. Points represent changes in Brier score, while error bars represent 95\% paired narrative-level bootstrap CIs. Negative values indicate improved probabilistic reliability following calibration.}
\label{fig:calibration_transfer}
\end{figure*}
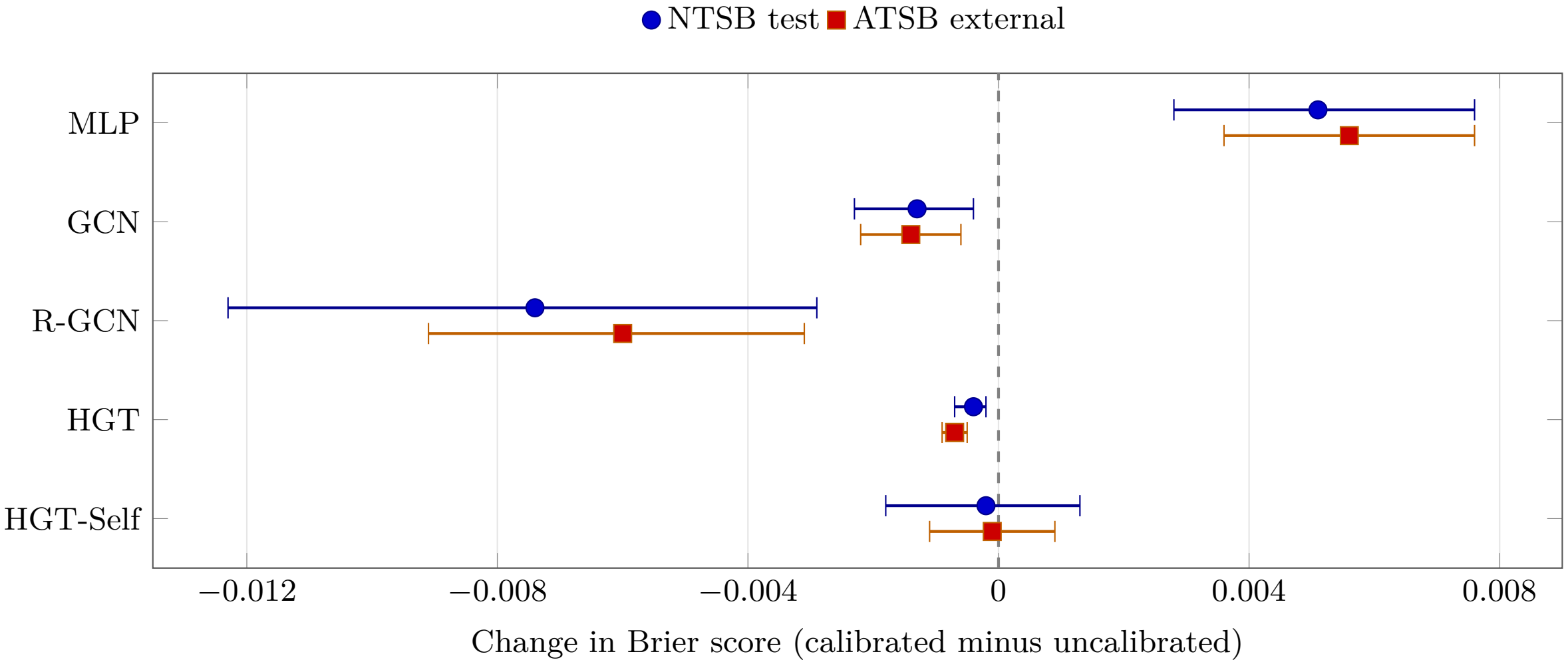

Figure~\ref{fig:calibration_transfer} presents the paired bootstrap differences between calibrated and uncalibrated Brier scores. The corresponding CIs exclude zero in favour of calibration for GCN, R-GCN, and HGT across both datasets, whereas the MLP intervals indicate deterioration. The intervals for HGT-Self include zero, providing insufficient evidence of a consistent Brier score improvement.

These findings demonstrate that source-derived temperature scaling can improve probabilistic reliability in an external reporting environment without target-domain fitting, but its effectiveness remains architecture-dependent. Consequently, post-hoc calibration should be evaluated empirically rather than assumed to provide universal reliability improvements.

\subsection{Confidence-Based Selective Prediction and Risk--Coverage Analysis}
\label{subsec:results_selective_prediction}

The effectiveness of confidence-based selective prediction was assessed using the unchanged NTSB validation-derived routing thresholds. Table~\ref{tab:selective_routing_results} presents the resulting routing coverage, mean case-level prediction risk, and AURC across the NTSB test and ATSB external populations.

\begin{table*}[htbp]
\centering
\caption{Confidence-based routing coverage, mean case-level prediction risk, and AURC under unchanged NTSB validation-derived decision thresholds. Bold values indicate the lowest risk or AURC within each dataset.}
\label{tab:selective_routing_results}
\small
\setlength{\tabcolsep}{4.5pt}
\begin{tabular}{llrrrrrrr}
\toprule
& & \multicolumn{3}{c}{Routing coverage (\%)}
& \multicolumn{3}{c}{Mean case-level risk}
& \\
\cmidrule(lr){3-5}
\cmidrule(lr){6-8}
Dataset & Model & Accept & Verify & Abstain & Accept & Verify & Abstain & AURC \\
\midrule

\multirow{5}{*}{NTSB}
& MLP & 30.00 & 40.00 & 30.00 & 0.1576 & 0.1819 & 0.2595 & 0.1684 \\
& GCN & 20.00 & 53.33 & 26.67 & \textbf{0.1099} & \textbf{0.1394} & 0.2475 & \textbf{0.1249} \\
& R-GCN & 33.33 & 43.33 & 23.33 & 0.1276 & 0.1579 & 0.2319 & 0.1365 \\
& HGT & 33.33 & 33.33 & 33.33 & 0.1580 & 0.1762 & 0.3038 & 0.1614 \\
& HGT-Self & 36.67 & 40.00 & 23.33 & 0.1460 & 0.1521 & \textbf{0.2058} & 0.1399 \\

\midrule

\multirow{5}{*}{ATSB}
& MLP & 22.00 & 30.00 & 48.00 & 0.1450 & 0.1466 & 0.3390 & 0.1694 \\
& GCN & 16.00 & 38.00 & 46.00 & \textbf{0.1097} & 0.1321 & 0.3078 & 0.1402 \\
& R-GCN & 22.00 & 34.00 & 44.00 & 0.1154 & \textbf{0.1251} & 0.2794 & \textbf{0.1283} \\
& HGT & 12.00 & 46.00 & 42.00 & 0.1354 & 0.1969 & 0.4037 & 0.1906 \\
& HGT-Self & 26.00 & 30.00 & 44.00 & 0.1211 & 0.1613 & \textbf{0.2747} & 0.1434 \\

\bottomrule
\end{tabular}
\end{table*}

All five architectures exhibited monotonically increasing mean prediction risk across the ACCEPT, VERIFY, and ABSTAIN routing groups in both evaluation populations. This ordering indicates that the implemented confidence mechanism distinguished groups of narratives with different levels of reference-based prediction disagreement.

GCN achieved the lowest accepted-case risk on both NTSB (0.1099) and ATSB (0.1097), although these values corresponded to relatively conservative acceptance rates of 20\% and 16\%, respectively. R-GCN achieved a comparatively favourable external coverage--risk balance, retaining 22\% of ATSB narratives with a mean accepted-case risk of 0.1154.

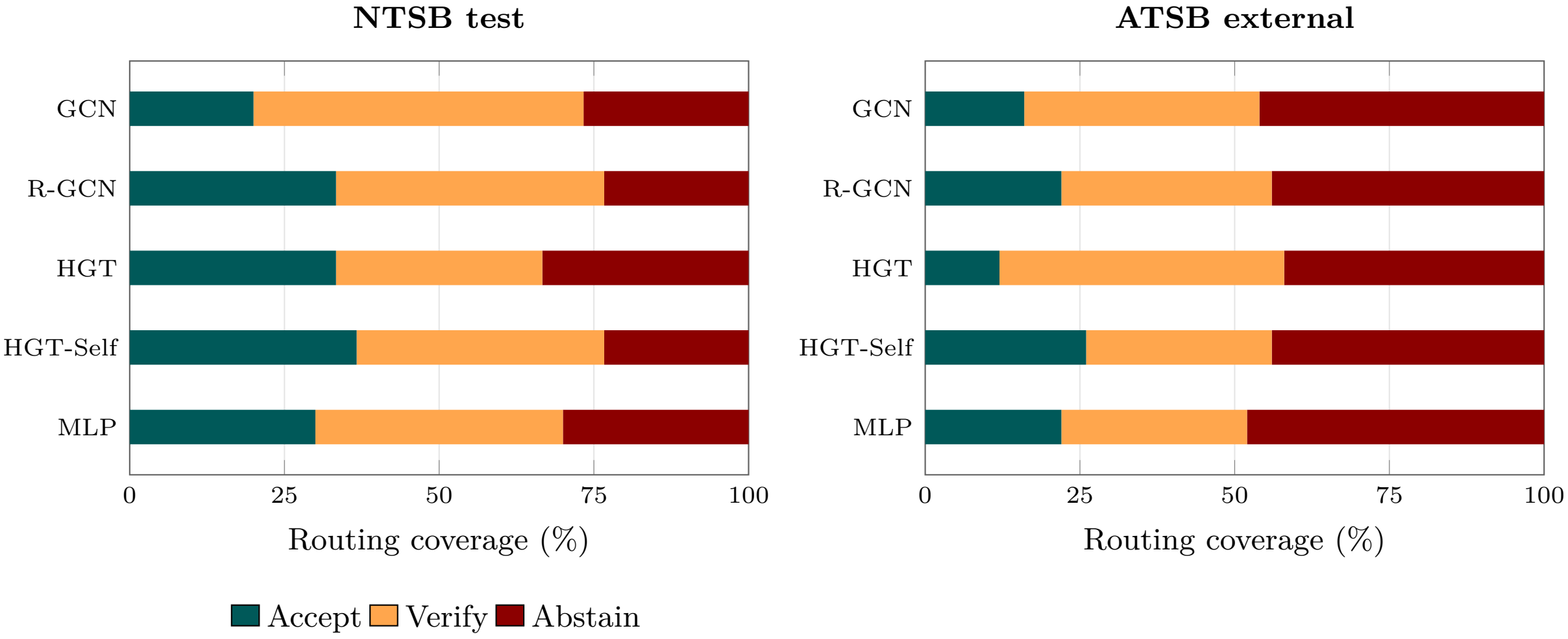
\begin{figure*}[htbp]
\centering
\begin{tikzpicture}

\pgfplotsset{
    routingaxis/.style={
        xbar stacked,
        width=0.43\textwidth,
        height=5.8cm,
        xmin=0,
        xmax=100,
        ymin=0.4,
        ymax=5.6,
        ytick={1,2,3,4,5},
        yticklabels={MLP,HGT-Self,HGT,R-GCN,GCN},
        xtick={0,25,50,75,100},
        xlabel={Routing coverage (\%)},
        tick label style={font=\scriptsize},
        label style={font=\small},
        title style={font=\small\bfseries},
        xmajorgrids=true,
        grid style={gray!20},
        axis line style={black!60}
    }
}


\begin{axis}[
    routingaxis,
    name=ntsb,
    title={NTSB test},
    legend style={
        at={(0.5,-0.28)},
        anchor=north,
        legend columns=3,
        draw=none,
        font=\small
    }
]

\addplot[fill=teal!70!black,draw=none]
coordinates {
    (30,1)
    (36.6667,2)
    (33.3333,3)
    (33.3333,4)
    (20,5)
};

\addplot[fill=orange!70,draw=none]
coordinates {
    (40,1)
    (40,2)
    (33.3333,3)
    (43.3333,4)
    (53.3333,5)
};

\addplot[fill=red!55!black,draw=none]
coordinates {
    (30,1)
    (23.3333,2)
    (33.3333,3)
    (23.3333,4)
    (26.6667,5)
};

\legend{Accept,Verify,Abstain}

\end{axis}


\begin{axis}[
    routingaxis,
    at={(ntsb.east)},
    anchor=west,
    xshift=1.8cm,
    title={ATSB external}
]

\addplot[fill=teal!70!black,draw=none]
coordinates {
    (22,1)
    (26,2)
    (12,3)
    (22,4)
    (16,5)
};

\addplot[fill=orange!70,draw=none]
coordinates {
    (30,1)
    (30,2)
    (46,3)
    (34,4)
    (38,5)
};

\addplot[fill=red!55!black,draw=none]
coordinates {
    (48,1)
    (44,2)
    (42,3)
    (44,4)
    (46,5)
};

\end{axis}

\end{tikzpicture}
\caption{Distribution of narratives across the accept, verify, and abstain routing states under unchanged NTSB validation-derived confidence thresholds. All architectures exhibit increased abstention and reduced acceptance on ATSB.}
\label{fig:routing_distribution}
\end{figure*}

Figure~\ref{fig:routing_distribution} illustrates the changes in routing behaviour across reporting environments. All architectures exhibited reduced acceptance and increased abstention on ATSB despite retaining the original NTSB-derived confidence thresholds. External abstention rates ranged from 42\% to 48\%, compared with 23.33\% to 33.33\% on NTSB. These changes indicate that the external narratives were more frequently assigned to the lowest-confidence routing state without requiring explicit external threshold adaptation.

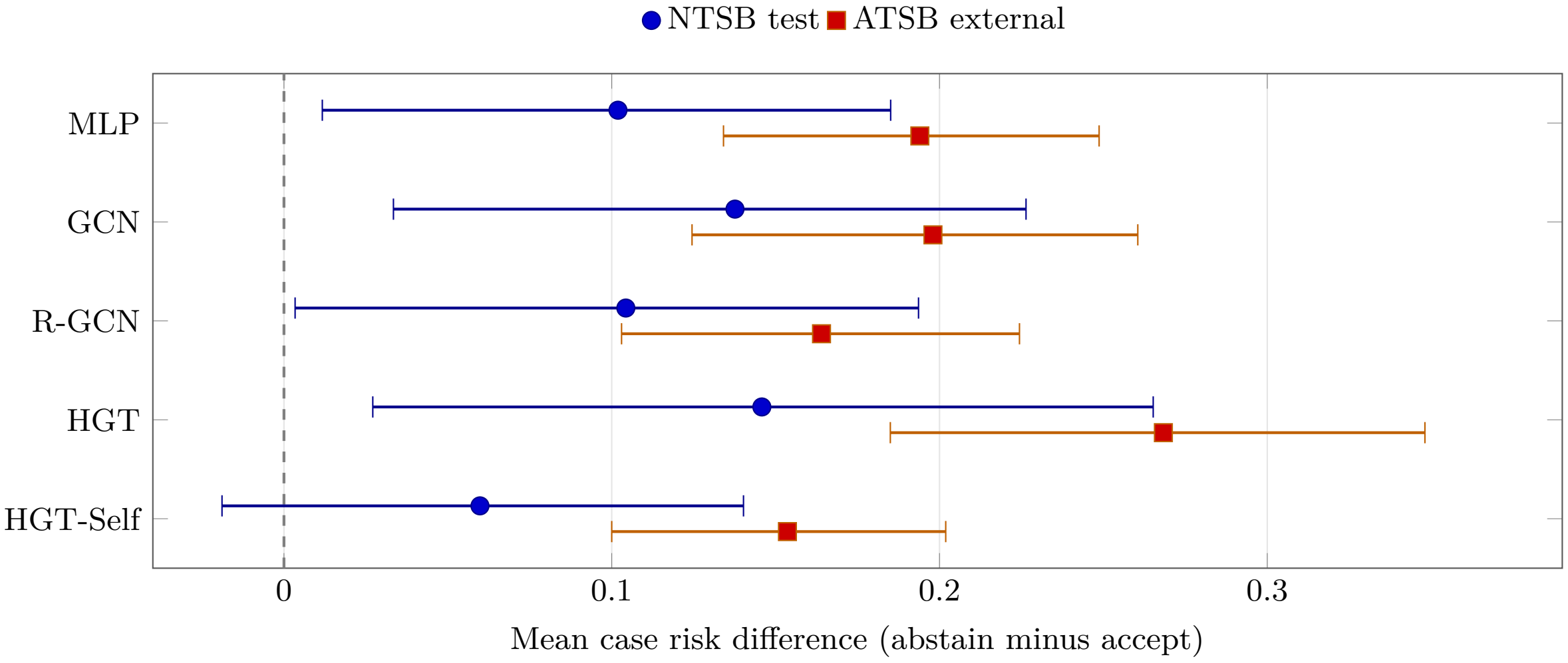
\begin{figure*}[htbp]
\centering
\begin{tikzpicture}
\begin{axis}[
    width=0.85\textwidth,
    height=6.5cm,
    xmin=-0.04,
    xmax=0.39,
    ymin=0.5,
    ymax=5.5,
    xlabel={Mean case risk difference (abstain minus accept)},
    ytick={1,2,3,4,5},
    yticklabels={HGT-Self,HGT,R-GCN,GCN,MLP},
    xtick={0,0.1,0.2,0.3},
    tick label style={font=\small},
    label style={font=\small},
    xmajorgrids=true,
    grid style={gray!20},
    axis line style={black!65},
    legend style={
        at={(0.5,1.05)},
        anchor=south,
        legend columns=2,
        draw=none,
        font=\small
    }
]

\addplot[gray,dashed,thick,forget plot]
coordinates {(0,0.5) (0,5.5)};

\addplot+[
    only marks,
    mark=*,
    mark size=2.5pt,
    blue!55!black,
    error bars/.cd,
    x dir=both,
    x explicit,
    error bar style={thick},
    error mark options={rotate=90,mark size=3pt}
]
coordinates {
    (0.1019,5.13) += (0.0832,0) -= (0.0902,0)
    (0.1376,4.13) += (0.0888,0) -= (0.1042,0)
    (0.1043,3.13) += (0.0893,0) -= (0.1009,0)
    (0.1458,2.13) += (0.1194,0) -= (0.1187,0)
    (0.0598,1.13) += (0.0804,0) -= (0.0787,0)
};

\addlegendentry{NTSB test}

\addplot+[
    only marks,
    mark=square*,
    mark size=2.5pt,
    orange!75!black,
    error bars/.cd,
    x dir=both,
    x explicit,
    error bar style={thick},
    error mark options={rotate=90,mark size=3pt}
]
coordinates {
    (0.1940,4.87) += (0.0547,0) -= (0.0599,0)
    (0.1980,3.87) += (0.0625,0) -= (0.0735,0)
    (0.1640,2.87) += (0.0604,0) -= (0.0610,0)
    (0.2683,1.87) += (0.0798,0) -= (0.0833,0)
    (0.1536,0.87) += (0.0483,0) -= (0.0536,0)
};

\addlegendentry{ATSB external}

\end{axis}
\end{tikzpicture}
\caption{Differences in mean case-level prediction risk between abstained and accepted narratives across the NTSB test and ATSB external populations. Error bars represent 95\% narrative-level bootstrap CIs. Positive differences indicate that the routing policy separates higher-risk narratives from lower-risk accepted narratives.}
\label{fig:risk_separation}
\end{figure*}

The paired risk separation analysis presented in Fig.~\ref{fig:risk_separation} further demonstrates that abstained narratives exhibited higher mean prediction risk than accepted narratives. The corresponding 95\% CIs excluded zero for all five architectures on ATSB and four architectures on NTSB, with HGT-Self representing the exception. The full HGT exhibited the largest external risk separation of approximately 0.2683, although its comparatively high abstained-case risk and low acceptance coverage demonstrate that risk separation alone is insufficient for establishing overall selective reliability.

Risk--coverage analysis provides a complementary assessment across alternative acceptance levels. GCN achieved the lowest NTSB AURC of 0.1249, whereas R-GCN achieved the lowest ATSB AURC of 0.1283. The full HGT exhibited the highest external AURC of 0.1906, indicating comparatively weaker confidence-based prioritisation across coverage levels.

The combined findings demonstrate that narrative-level confidence provides an informative, although imperfect, signal for prioritising semantic predictions for subsequent human assessment. However, accepted narratives continued to exhibit non-negligible reference disagreement. Consequently, the ACCEPT state should not be interpreted as guaranteeing semantic correctness, formal safety approval, or operational readiness.

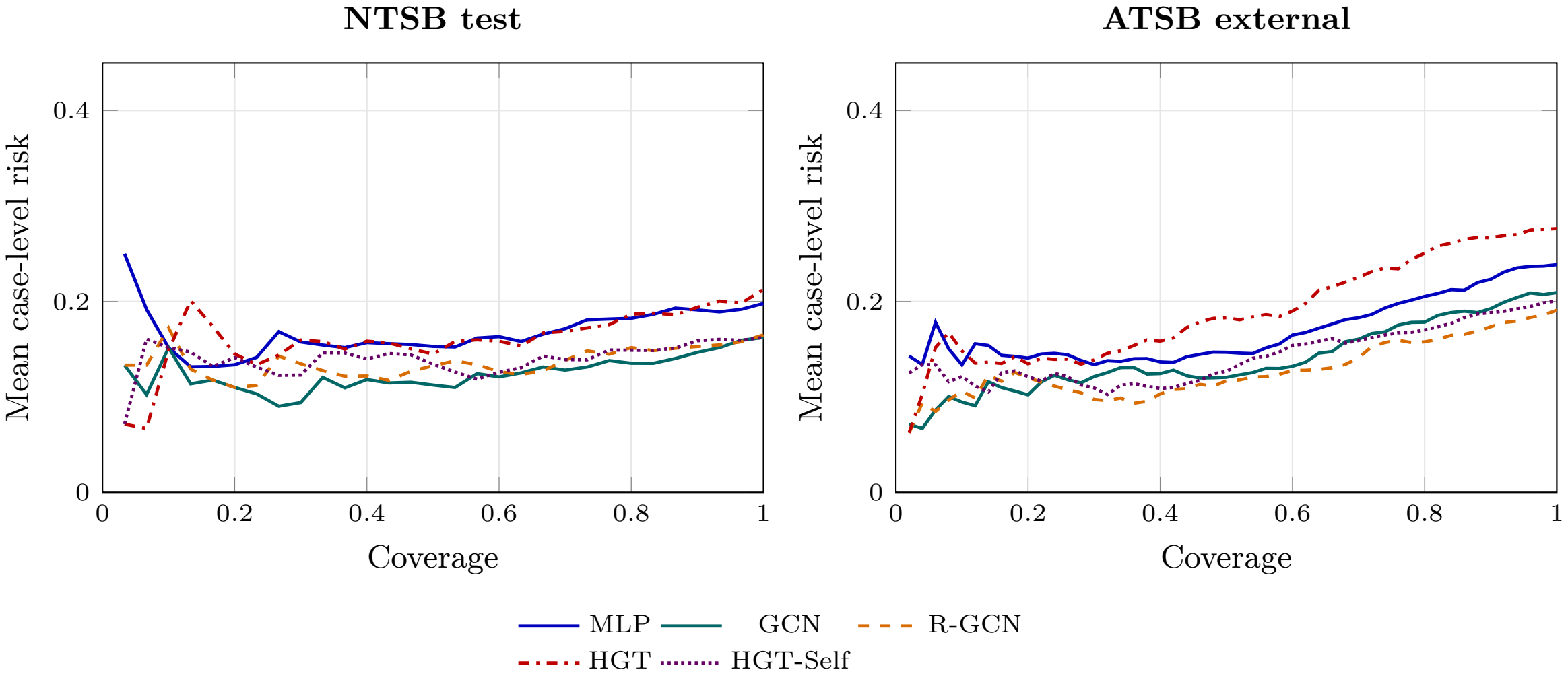
\begin{figure*}[htbp]
\centering
\begin{tikzpicture}
\begin{groupplot}[
 group style={group size=2 by 1,horizontal sep=1.3cm},
 width=0.44\textwidth,height=5.8cm,
 xmin=0,xmax=1,ymin=0,ymax=0.45,
 xtick={0,0.2,0.4,0.6,0.8,1},
 xlabel={Coverage},ylabel={Mean case-level risk},
 tick label style={font=\scriptsize},label style={font=\small},
 title style={font=\small\bfseries},grid=major,grid style={gray!20},
 legend style={font=\scriptsize,draw=none,legend columns=3},
 every axis plot/.append style={mark=none,line width=0.9pt}]
\nextgroupplot[title={NTSB test},legend to name=rclegend]
\addplot[blue!75!black,solid] coordinates {
(0.03333333,0.25000000) (0.06666667,0.19166667) (0.10000000,0.15158730) (0.13333333,0.13154762) (0.16666667,0.13190476) (0.20000000,0.13373016) (0.23333333,0.14141156) (0.26666667,0.16837798) (0.30000000,0.15760582) (0.33333333,0.15434524) (0.36666667,0.15167749) (0.40000000,0.15689484) (0.43333333,0.15581502) (0.46666667,0.15488946) (0.50000000,0.15289683) (0.53333333,0.15226935) (0.56666667,0.16169468) (0.60000000,0.16312831) (0.63333333,0.15805138) (0.66666667,0.16577381) (0.70000000,0.17148526) (0.73333333,0.18073593) (0.76666667,0.18157350) (0.80000000,0.18234127) (0.83333333,0.18647619) (0.86666667,0.19304029) (0.90000000,0.19118166) (0.93333333,0.18911565) (0.96666667,0.19178982) (1.00000000,0.19789683)
};
\addlegendentry{MLP}
\addplot[teal!80!black,solid] coordinates {
(0.03333333,0.13333333) (0.06666667,0.10238095) (0.10000000,0.15158730) (0.13333333,0.11369048) (0.16666667,0.11761905) (0.20000000,0.10992063) (0.23333333,0.10314626) (0.26666667,0.09025298) (0.30000000,0.09411376) (0.33333333,0.12041667) (0.36666667,0.10946970) (0.40000000,0.11820437) (0.43333333,0.11460623) (0.46666667,0.11534864) (0.50000000,0.11242063) (0.53333333,0.10985863) (0.56666667,0.12440476) (0.60000000,0.12096561) (0.63333333,0.12512531) (0.66666667,0.13136905) (0.70000000,0.12808957) (0.73333333,0.13135823) (0.76666667,0.13806936) (0.80000000,0.13529266) (0.83333333,0.13521429) (0.86666667,0.14027015) (0.90000000,0.14664903) (0.93333333,0.15161565) (0.96666667,0.15931856) (1.00000000,0.16234127)
};
\addlegendentry{GCN}
\addplot[orange!85!black,dashed] coordinates {
(0.03333333,0.13333333) (0.06666667,0.13333333) (0.10000000,0.17222222) (0.13333333,0.12916667) (0.16666667,0.11761905) (0.20000000,0.10992063) (0.23333333,0.11207483) (0.26666667,0.14270833) (0.30000000,0.13478836) (0.33333333,0.12755952) (0.36666667,0.12164502) (0.40000000,0.12192460) (0.43333333,0.11735348) (0.46666667,0.12682823) (0.50000000,0.13265873) (0.53333333,0.13776042) (0.56666667,0.13385854) (0.60000000,0.12642196) (0.63333333,0.12352757) (0.66666667,0.12735119) (0.70000000,0.13829365) (0.73333333,0.14824134) (0.76666667,0.14469462) (0.80000000,0.15168651) (0.83333333,0.14847619) (0.86666667,0.15100733) (0.90000000,0.15282187) (0.93333333,0.15450680) (0.96666667,0.15779967) (1.00000000,0.16503968)
};
\addlegendentry{R-GCN}
\addplot[red!75!black,dashdotted] coordinates {
(0.03333333,0.07142857) (0.06666667,0.06696429) (0.10000000,0.14880952) (0.13333333,0.20089286) (0.16666667,0.17404762) (0.20000000,0.14503968) (0.23333333,0.13384354) (0.26666667,0.14389881) (0.30000000,0.15965608) (0.33333333,0.15797619) (0.36666667,0.15010823) (0.40000000,0.15843254) (0.43333333,0.15650183) (0.46666667,0.15042517) (0.50000000,0.14484127) (0.53333333,0.15811012) (0.56666667,0.15983894) (0.60000000,0.15836640) (0.63333333,0.15332080) (0.66666667,0.16708333) (0.70000000,0.16865079) (0.73333333,0.17234848) (0.76666667,0.17572464) (0.80000000,0.18663194) (0.83333333,0.18773810) (0.86666667,0.18601190) (0.90000000,0.19393739) (0.93333333,0.20040391) (0.96666667,0.19841954) (1.00000000,0.21263889)
};
\addlegendentry{HGT}
\addplot[violet!80!black,densely dotted] coordinates {
(0.03333333,0.07142857) (0.06666667,0.16071429) (0.10000000,0.15158730) (0.13333333,0.14702381) (0.16666667,0.13190476) (0.20000000,0.14117063) (0.23333333,0.13120748) (0.26666667,0.12261905) (0.30000000,0.12288360) (0.33333333,0.14630952) (0.36666667,0.14599567) (0.40000000,0.13978175) (0.43333333,0.14551282) (0.46666667,0.14404762) (0.50000000,0.13444444) (0.53333333,0.12604167) (0.56666667,0.11862745) (0.60000000,0.12592593) (0.63333333,0.13057644) (0.66666667,0.14279762) (0.70000000,0.13917234) (0.73333333,0.13890693) (0.76666667,0.14917184) (0.80000000,0.14890873) (0.83333333,0.14866667) (0.86666667,0.15119048) (0.90000000,0.15881834) (0.93333333,0.16028912) (0.96666667,0.15935961) (1.00000000,0.16238095)
};
\addlegendentry{HGT-Self}
\nextgroupplot[title={ATSB external}]
\addplot[blue!75!black,solid] coordinates {
(0.02000000,0.14285714) (0.04000000,0.13392857) (0.06000000,0.17817460) (0.08000000,0.15029762) (0.10000000,0.13357143) (0.12000000,0.15575397) (0.14000000,0.15391156) (0.16000000,0.14360119) (0.18000000,0.14246032) (0.20000000,0.14071429) (0.22000000,0.14496753) (0.24000000,0.14570742) (0.26000000,0.14411454) (0.28000000,0.13828493) (0.30000000,0.13382784) (0.32000000,0.13796360) (0.34000000,0.13720103) (0.36000000,0.13999542) (0.38000000,0.14014604) (0.40000000,0.13671016) (0.42000000,0.13615254) (0.44000000,0.14208500) (0.46000000,0.14460304) (0.48000000,0.14691125) (0.50000000,0.14674908) (0.52000000,0.14591258) (0.54000000,0.14544668) (0.56000000,0.15141287) (0.58000000,0.15538714) (0.60000000,0.16479090) (0.62000000,0.16753958) (0.64000000,0.17206960) (0.66000000,0.17632506) (0.68000000,0.18094295) (0.70000000,0.18291601) (0.72000000,0.18638202) (0.74000000,0.19316899) (0.76000000,0.19795402) (0.78000000,0.20142528) (0.80000000,0.20531822) (0.82000000,0.20844054) (0.84000000,0.21240624) (0.86000000,0.21182703) (0.88000000,0.21979687) (0.90000000,0.22324583) (0.92000000,0.23081502) (0.94000000,0.23521257) (0.96000000,0.23682273) (0.98000000,0.23709165) (1.00000000,0.23859982)
};
\addplot[teal!80!black,solid] coordinates {
(0.02000000,0.07142857) (0.04000000,0.06696429) (0.06000000,0.08630952) (0.08000000,0.10044643) (0.10000000,0.09464286) (0.12000000,0.09077381) (0.14000000,0.11590136) (0.16000000,0.10974702) (0.18000000,0.10609992) (0.20000000,0.10215659) (0.22000000,0.11559690) (0.24000000,0.12263049) (0.26000000,0.11800507) (0.28000000,0.11467818) (0.30000000,0.12131868) (0.32000000,0.12545501) (0.34000000,0.13068035) (0.36000000,0.13082774) (0.38000000,0.12394207) (0.40000000,0.12441163) (0.42000000,0.12801108) (0.44000000,0.12219239) (0.46000000,0.11977823) (0.48000000,0.11999580) (0.50000000,0.12052930) (0.52000000,0.12310510) (0.54000000,0.12549010) (0.56000000,0.12993688) (0.58000000,0.12976664) (0.60000000,0.13210775) (0.62000000,0.13644836) (0.64000000,0.14585623) (0.66000000,0.14749695) (0.68000000,0.15786468) (0.70000000,0.16049712) (0.72000000,0.16645554) (0.74000000,0.16819374) (0.76000000,0.17528075) (0.78000000,0.17811238) (0.80000000,0.17834707) (0.82000000,0.18537925) (0.84000000,0.18840594) (0.86000000,0.18983836) (0.88000000,0.18836476) (0.90000000,0.19251221) (0.92000000,0.19919673) (0.94000000,0.20426701) (0.96000000,0.20894002) (0.98000000,0.20722696) (1.00000000,0.20933242)
};
\addplot[orange!85!black,dashed] coordinates {
(0.02000000,0.06250000) (0.04000000,0.09375000) (0.06000000,0.08472222) (0.08000000,0.09687500) (0.10000000,0.10607143) (0.12000000,0.09880952) (0.14000000,0.12278912) (0.16000000,0.11636905) (0.18000000,0.12566138) (0.20000000,0.12023810) (0.22000000,0.11536797) (0.24000000,0.11130952) (0.26000000,0.10755495) (0.28000000,0.10433673) (0.30000000,0.09738095) (0.32000000,0.09610234) (0.34000000,0.09885262) (0.36000000,0.09336081) (0.38000000,0.09546462) (0.40000000,0.10319139) (0.42000000,0.10780133) (0.44000000,0.10858308) (0.46000000,0.11317885) (0.48000000,0.11124084) (0.50000000,0.11679121) (0.52000000,0.11779374) (0.54000000,0.12083842) (0.56000000,0.12128467) (0.58000000,0.12356796) (0.60000000,0.12778236) (0.62000000,0.12796142) (0.64000000,0.12877032) (0.66000000,0.13055001) (0.68000000,0.13406324) (0.70000000,0.14094715) (0.72000000,0.15265695) (0.74000000,0.15697703) (0.76000000,0.15942500) (0.78000000,0.15693975) (0.80000000,0.15770375) (0.82000000,0.16036139) (0.84000000,0.16447977) (0.86000000,0.16563804) (0.88000000,0.16897582) (0.90000000,0.17355413) (0.92000000,0.17793339) (0.94000000,0.17946672) (0.96000000,0.18316831) (0.98000000,0.18580773) (1.00000000,0.19084158)
};
\addplot[red!75!black,dashdotted] coordinates {
(0.02000000,0.06250000) (0.04000000,0.10267857) (0.06000000,0.15178571) (0.08000000,0.16741071) (0.10000000,0.14821429) (0.12000000,0.13541667) (0.14000000,0.13647959) (0.16000000,0.13504464) (0.18000000,0.14226190) (0.20000000,0.13470238) (0.22000000,0.14063853) (0.24000000,0.13933532) (0.26000000,0.13960623) (0.28000000,0.13439626) (0.30000000,0.13876984) (0.32000000,0.14572173) (0.34000000,0.14817927) (0.36000000,0.15383598) (0.38000000,0.15977444) (0.40000000,0.15845238) (0.42000000,0.16189604) (0.44000000,0.17271895) (0.46000000,0.17858735) (0.48000000,0.18225733) (0.50000000,0.18296703) (0.52000000,0.18073753) (0.54000000,0.18392009) (0.56000000,0.18628009) (0.58000000,0.18416698) (0.60000000,0.18993284) (0.62000000,0.19791888) (0.64000000,0.21182320) (0.66000000,0.21550533) (0.68000000,0.22019635) (0.70000000,0.22533359) (0.72000000,0.23122711) (0.74000000,0.23511286) (0.76000000,0.23418884) (0.78000000,0.24420964) (0.80000000,0.25060440) (0.82000000,0.25821161) (0.84000000,0.26099228) (0.86000000,0.26509711) (0.88000000,0.26718906) (0.90000000,0.26680708) (0.92000000,0.26915910) (0.94000000,0.27008125) (0.96000000,0.27487122) (0.98000000,0.27563916) (1.00000000,0.27637637)
};
\addplot[violet!80!black,densely dotted] coordinates {
(0.02000000,0.12500000) (0.04000000,0.13392857) (0.06000000,0.13373016) (0.08000000,0.11592262) (0.10000000,0.12130952) (0.12000000,0.11150794) (0.14000000,0.10510204) (0.16000000,0.12529762) (0.18000000,0.12724868) (0.20000000,0.12119048) (0.22000000,0.11666667) (0.24000000,0.12480159) (0.26000000,0.12111862) (0.28000000,0.11246729) (0.30000000,0.10941392) (0.32000000,0.10257555) (0.34000000,0.11222797) (0.36000000,0.11392959) (0.38000000,0.11122277) (0.40000000,0.10878663) (0.42000000,0.10995552) (0.44000000,0.11404845) (0.46000000,0.11724200) (0.48000000,0.12426168) (0.50000000,0.12679121) (0.52000000,0.13393385) (0.54000000,0.14054742) (0.56000000,0.14267072) (0.58000000,0.14694644) (0.60000000,0.15395299) (0.62000000,0.15543838) (0.64000000,0.15839343) (0.66000000,0.16116939) (0.68000000,0.15642911) (0.70000000,0.15910256) (0.72000000,0.16209046) (0.74000000,0.16491684) (0.76000000,0.16715587) (0.78000000,0.16767751) (0.80000000,0.17015224) (0.82000000,0.17362414) (0.84000000,0.17693071) (0.86000000,0.18299046) (0.88000000,0.18694847) (0.90000000,0.18834961) (0.92000000,0.18968984) (0.94000000,0.19230282) (0.96000000,0.19480693) (0.98000000,0.19848434) (1.00000000,0.20076465)
};
\end{groupplot}
\end{tikzpicture}
\par\smallskip
\ref{rclegend}
\caption{Narrative-level risk--coverage curves for the five comparative architectures on the locked NTSB test and ATSB external reference subsets. Narratives are retained in descending order of calibrated confidence. Risk denotes mean reference-based semantic disagreement among retained narratives. Lower curves indicate lower disagreement at comparable coverage.}
\label{fig:risk_coverage_curves}
\end{figure*}

Figure~\ref{fig:risk_coverage_curves} presents the complete risk--coverage profiles of the comparative architectures. On NTSB, GCN achieved the lowest AURC (0.1249), whereas R-GCN achieved the lowest external AURC (0.1283). At full external coverage, R-GCN exhibited a mean case-level prediction risk of 0.1908, compared with 0.2093 for GCN, 0.2386 for MLP, and 0.2764 for the full HGT. These findings indicate that architectural differences influence both aggregate prediction error and the effectiveness of confidence-based narrative prioritisation. Nevertheless, the risk--coverage profiles do not establish an error-free acceptance region or an independently validated operational safety threshold.

\section{Discussion}
\label{sec:discussion}

This study investigated trustworthy aviation safety narrative analysis by integrating ontology-defined semantic prediction, contextual language representations, linguistic graph learning, probability calibration, and confidence-based selective decision-making. The findings demonstrate that predictive effectiveness, architectural complexity, probabilistic reliability, and selective decision behaviour represent complementary but distinct dimensions of engineering AI trustworthiness. In particular, the results indicate that greater architectural expressiveness does not necessarily improve predictive reliability, that calibration effectiveness depends on the underlying architecture, and that confidence-based routing can distinguish narratives with different levels of reference disagreement across reporting environments.

\subsection{Semantic Knowledge Representation and Architectural Effectiveness}
\label{subsec:discussion_knowledge}

RQ1 and RQ2 examined the effectiveness of ontology-defined semantic prediction and the contribution of linguistic graph learning beyond contextual document representations. The relatively strong performance of the text-only baseline indicates that pretrained contextual representations capture substantial safety-relevant information from aviation narratives. Nevertheless, the improvements achieved by GCN and R-GCN across both evaluation populations suggest that linguistic connectivity can provide complementary information beyond document-level contextual representations.

The comparative architectural results challenge the assumption that increasingly expressive graph-learning mechanisms necessarily improve semantic prediction. Although heterogeneous graph architectures are designed to accommodate multiple node and relation types \citep{hu2020heterogeneous}, the full HGT consistently underperformed its parameter-matched self-only counterpart in Micro-F1. This finding suggests that the availability of heterogeneous connectivity alone is insufficient to ensure effective information propagation. Graph construction quality, relation relevance, supervision availability, and architectural inductive biases may influence whether message passing provides useful contextual enrichment or introduces information that is less relevant to the prediction objective.

The comparatively favourable performance of R-GCN on ATSB suggests that relation-specific propagation may provide a useful balance between structural expressiveness and predictive complexity. However, the present experiments do not isolate the individual mechanisms responsible for this behaviour. The results therefore support empirical architectural selection rather than establishing the universal superiority of a particular graph-learning architecture.

Category-level analysis further demonstrates that strong aggregate performance does not imply comprehensive semantic reliability. While frequently represented aircraft, operational, and hazard categories were generally predicted effectively, contributory and procedural categories remained challenging. This distinction is particularly important in aviation safety analysis, where infrequently documented factors may nevertheless have substantial investigative relevance. Moreover, the concentration of uncertain reference assessments within causal and contributory categories highlights the limitations of establishing such relationships exclusively from narrative evidence.

Unlike approaches directed towards aviation causal knowledge graph construction and knowledge-guided reasoning \citep{xu2024causation,wang2024information,cheng2026ashckg,lin2026ai4airsafe}, the present framework separates ontology-defined prediction targets from the linguistic graph used for computational representation. Its contribution therefore concerns occurrence-level semantic identification rather than reconstruction or verification of complete causal relationships.

\subsection{Probabilistic Reliability and Cross-Dataset Generalisation}
\label{subsec:discussion_reliability}

RQ3 and RQ5 investigated whether predictive reliability and calibration could be maintained across different aviation reporting environments. The reductions in external Micro-F1 across all architectures demonstrate that useful source-domain performance does not guarantee equivalent external behaviour. Differences in reporting conventions, narrative composition, semantic prevalence, and reference characteristics may contribute to these changes, although their individual effects cannot be established from the present evaluation.

R-GCN exhibited the smallest external Micro-F1 reduction and achieved the strongest external performance across several predictive measures. Nevertheless, the common-support Macro-F1 analysis revealed degradation across all architectures, demonstrating that aggregate performance can conceal weaknesses in less frequently represented semantic categories. Cross-dataset reliability should therefore be evaluated using complementary measures rather than a single aggregate classification score.

The calibration findings similarly demonstrate that probability adjustment is not universally beneficial. Although temperature scaling improved the probabilistic reliability of GCN and R-GCN across both reporting environments, it deteriorated all three evaluated probabilistic measures for the text-only baseline. These contrasting outcomes indicate that calibration effectiveness depends on the relationship between source-derived confidence distributions and the reference characteristics of subsequent evaluation populations.

Importantly, the improvements observed for R-GCN were achieved without external calibration fitting. This provides evidence that source-derived calibration can retain practical value under changes in reporting environment, although such transferability must be assessed rather than assumed. Furthermore, improved probability calibration should not be interpreted as resolving uncertainty arising from incomplete narratives, ambiguous causal evidence, or limitations in reference annotation.

\subsection{Selective Decision-Making and Human Oversight}
\label{subsec:discussion_oversight}

RQ4 examined whether predictive confidence could support the prioritisation of human oversight through explicit accept--verify--abstain actions. The consistent ordering of mean prediction risk across the three routing groups demonstrates that narrative-level confidence provides a useful signal for distinguishing predictions with different levels of reference disagreement. The increased abstention observed on ATSB further indicates that the source-derived routing policy responds to changes in external confidence distributions without requiring target-specific threshold adaptation.

These findings extend conventional selective prediction principles \citep{chow1970optimum,geifman2017selective} towards a structured decision-support setting in which different confidence levels correspond to distinct recommendations for subsequent assessment. Rather than treating all automated predictions uniformly, the framework provides a mechanism for identifying outputs that may require additional scrutiny.

Nevertheless, accepted narratives continued to exhibit non-negligible prediction error, and the lowest accepted-case risks were associated with relatively conservative coverage. Consequently, confidence-based acceptance cannot be equated with guaranteed correctness or operational safety. The routing thresholds represent empirical operating points rather than validated engineering risk tolerances.

The observed category-level weaknesses also expose a limitation of aggregate narrative confidence. High confidence across frequently represented categories may conceal uncertainty or systematic prediction errors in individual safety-critical categories. Future decision policies should therefore consider category-specific confidence, asymmetric error costs, and mandatory verification requirements for consequential semantic assessments.

The framework is consistent with broader research on hybrid human--AI engineering systems, which emphasises the integration of automated capabilities with human expertise and accountability \citep{trappey2026human,trappey2026hybrid}. However, the implemented routing mechanism establishes only a computational foundation for prospective human oversight. Its effects on reviewer workload, decision quality, automation bias, and collaborative performance remain to be evaluated through direct human studies.

\subsection{Implications for Trustworthy Engineering AI}
\label{subsec:discussion_engineering}

The principal engineering contribution of this study is the integration of semantic knowledge representation, comparative architectural evaluation, uncertainty-aware supervision, calibration transfer, and selective decision control within a common assessment framework. The findings demonstrate why these components should be evaluated jointly when developing AI-supported engineering information systems.

From a reliability perspective, the comparative and structural ablation results indicate that model selection should be supported by empirical evidence rather than architectural complexity alone. From an accountability perspective, explicit routing recommendations provide a mechanism for limiting automated acceptance and identifying cases requiring further assessment. From a traceability perspective, the preservation of annotation evidence identifiers, linguistic text spans, predictive probabilities, and routing decisions supports subsequent inspection of the computational workflow.

The matched reference-sensitivity analysis additionally demonstrates that evaluation outcomes depend on the quality and provenance of semantic references. Changes in comparative performance following annotation revision highlight the risks of treating automatically generated reference annotations as independently established ground truth. Transparent reporting of reference construction, uncertainty masking, and annotation revisions is therefore an important component of trustworthy engineering AI evaluation.

Within the context of hybrid human--AI and agentic engineering systems, the framework illustrates a bounded decision-support mechanism in which automated actions are constrained by predefined confidence policies. Its relevance lies in controlled delegation and explicit deferral rather than unrestricted autonomous reasoning. The framework does not independently establish causal explanations, replace aviation investigators, or demonstrate autonomous engineering decision-making.

\subsection{Limitations and Future Work}
\label{subsec:limitations}

Several limitations should be considered when interpreting the findings. First, although the experimental benchmark comprises 650 narratives, the principal batch-approved reference evaluation is based on relatively small held-out subsets of 30 NTSB and 50 ATSB narratives. The reference verification scope was reduced following preliminary computational evaluation, and complete benchmark provenance across related research collections remains unresolved. Consequently, the findings should be interpreted as exploratory evidence rather than definitive estimates of population-level performance or fully established cross-project independence.

Second, the supervision strategy incorporates AI-generated annotations, while the evaluation references were produced through AI-assisted annotation and researcher batch approval rather than independent multi-expert assessment. The use of a common annotation model during training-reference generation and initial held-out annotation may introduce correlated semantic biases. Furthermore, independent inter-annotator agreement was not established. Future work should incorporate independently annotated reference populations, aviation-domain expert adjudication, and systematic assessment of annotation consistency.

Third, the implemented graphs represent linguistic structure rather than verified occurrence-specific safety knowledge graphs. The prediction task identifies the presence of semantic categories without extracting their complete entity endpoints, causal direction, or contextual relationships. Future investigations should examine whether independently validated semantic graph construction and explicit relation extraction improve predictive effectiveness and explanation fidelity.

Fourth, the comparative experiments employed a single training seed and frozen contextual representations. Although narrative-level bootstrap analysis quantifies evaluation sampling uncertainty, it does not capture variability associated with alternative model initialisations, training configurations, or representation adaptation. Repeated training, alternative graph construction strategies, and expanded external evaluation would provide stronger evidence concerning architectural robustness.

Finally, the confidence-based routing mechanism was evaluated computationally without a deployed human intervention workflow. The reported prediction risks measure disagreement with semantic references rather than operational aviation risk, and the study does not establish improvements in human performance or safety outcomes. Future research should investigate cost-sensitive and category-specific decision policies, explanation fidelity, uncertainty-aware interfaces, and prospective evaluation involving aviation safety professionals. Such studies are necessary to determine whether confidence-based selective prediction translates into measurable improvements in human--AI collaboration, investigative efficiency, and accountable engineering decision-making.

\section{Conclusion}
\label{sec:conclusion}

This study developed and evaluated a trustworthy AI framework for aviation safety narrative analysis by integrating ontology-defined semantic prediction, contextual language representations, linguistic graph learning, probability calibration, and confidence-based selective decision-making. The experimental benchmark comprised 650 narratives from two aviation reporting environments, enabling comparative architectural assessment and external reliability evaluation without target-domain adaptation.

The results demonstrate that linguistic graph propagation can improve semantic predictive effectiveness, although greater architectural complexity does not necessarily provide superior performance. GCN and R-GCN exhibited favourable comparative behaviour, whereas the full HGT consistently underperformed its parameter-matched self-only counterpart in Micro-F1. R-GCN achieved the highest external Micro-F1 of 0.8596 and demonstrated favourable calibration transfer, reducing the external Brier score from 0.1325 to 0.1265 without external calibration fitting.

The confidence-based accept--verify--abstain policy consistently distinguished narratives with different levels of reference-based prediction risk across both reporting environments. Increased external abstention further demonstrated the responsiveness of the source-derived routing policy to changes in predictive confidence. However, persistent category-level weaknesses and non-negligible accepted-case error highlight the limitations of relying exclusively on aggregate predictive performance or narrative-level confidence.

The principal contribution of this study is an integrated engineering informatics framework for evaluating semantic predictive effectiveness, architectural contribution, probabilistic reliability, external generalisation, and controlled automated decision-making. Rather than assuming that architectural complexity or confidence estimation inherently establishes trustworthiness, the findings emphasise empirical verification, transparent reference construction, and explicit limitations on automated acceptance.

Future research should prioritise independent expert annotation, category-sensitive uncertainty estimation, validated semantic graph construction, and prospective human--AI evaluation. These developments are necessary to establish whether confidence-based selective prediction can translate into measurable improvements in aviation safety analysis and accountable hybrid human--AI engineering systems.

\begingroup
\raggedbottom
\setlength{\parskip}{0pt}

\section*{Funding}
This research was supported by the SDAIA--KFUPM Joint Research Center for AI at King Fahd University of Petroleum and Minerals (KFUPM), Saudi Arabia, through the provision of research facilities and computational resources.

\section*{Declaration of competing interest}
The authors declare that they have no known competing financial interests or personal relationships that could have appeared to influence the work reported in this paper.

\section*{Data and code availability}
The NTSB data were obtained from its publicly accessible aviation accident data portal (\url{https://my.ntsb.gov/monthly}). The ATSB data were obtained directly from the Australian Transport Safety Bureau and may be requested by contacting the Bureau. Derived research artifacts and implementation code are available from the corresponding authors upon reasonable request, subject to applicable data-use conditions and institutional requirements.

\endgroup

\setlength{\bibsep}{0pt}
\bibliographystyle{elsarticle-num}
\bibliography{references}

@inproceedings{nanyonga2026transformer,
  title={Transformer-Based Deep Learning for Flight Phase Classification in ATSB Aviation Safety Reports},
  author={Nanyonga, Aziida and Wild, Graham},
  booktitle={AIAA AVIATION 2026 Forum},
  pages={4682},
  year={2026}
}

@inproceedings{chandra2023aviationbert,
  author    = {Chandra, Chetan and Jing, Xiao and
               Bendarkar, Mayank V. and Sawant, Kshitij and
               Elias, Lidya R. and Kirby, Michelle and
               Mavris, Dimitri N.},
  title     = {Aviation-{BERT}: A Preliminary Aviation-Specific
               Natural Language Model},
  booktitle = {AIAA AVIATION 2023 Forum},
  year      = {2023},
  pages     = {3436},
  publisher = {American Institute of Aeronautics and Astronautics},
  doi       = {10.2514/6.2023-3436}
}

@article{hou2025trustworthy,
  title={Towards trustworthy civil aviation hazards identification: An uncertainty-aware deep learning framework},
  author={Hou, Zhaoguo and Wang, Huawei and Xiong, Minglan and Zhou, Changwei and Yue, Yubin},
  journal={Advanced Engineering Informatics},
  volume={65},
  pages={103280},
  year={2025},
  publisher={Elsevier},
  doi={10.1016/j.aei.2025.103280}
}

@inproceedings{andrade2023safeaerobert,
  author    = {Andrade, Sequoia R. and Walsh, Hannah S.},
  title     = {{SafeAeroBERT}: Towards a Safety-Informed
               Aerospace-Specific Language Model},
  booktitle = {AIAA AVIATION 2023 Forum},
  year      = {2023},
  pages     = {3437},
  publisher = {American Institute of Aeronautics and Astronautics},
  doi       = {10.2514/6.2023-3437}
}

@article{chen2026arcem,
  author  = {Chen, Zhen and Li, Can and Wang, Ling and Xing, Yingying and
             Zhou, Qingqing and Zhang, Shiwen},
  title   = {Aviation Accident Report Causality Extraction Based on
             Transformer with {BERT}-Embeddings},
  journal = {Advanced Engineering Informatics},
  volume  = {72},
  pages   = {104496},
  year    = {2026},
  doi     = {10.1016/j.aei.2026.104496}
}

@article{nanyonga2026smollm2,
  title={Evaluating Aviation Safety Knowledge Extraction
         with SmolLM2: From Zero-Shot to Retrieval-Grounded
         Prompting},
  author={Nanyonga, Aziida and Yilmaz, Mustafa Tahsin
          and Hussain, Amir and Turhan, Ugur and Wild, Graham},
  journal={arXiv preprint arXiv:2611.34432},
  year={2026}
}

@article{xu2024causation,
  title={Causation correlation analysis of aviation accidents: A knowledge graph-based approach},
  author={Xu, Jihui and Chen, Lu and Xing, Huaixi and Tian, Wenjie},
  journal={Applied Sciences},
  volume={14},
  number={16},
  pages={6887},
  year={2024},
  publisher={MDPI}
}

@article{wang2024information,
  author  = {Chen, Lu and Xu, Jihui and Wu, Tianyu and Liu, Jie},
  title   = {Information Extraction of Aviation Accident Causation
             Knowledge Graph: An {LLM}-Based Approach},
  journal = {Electronics},
  volume  = {13},
  number  = {19},
  pages   = {3936},
  year    = {2024},
  doi     = {10.3390/electronics13193936}
}

@article{zhuang2026kemhgcn,
  author  = {Zhuang, Xiao and Cai, Jing and Zhou, Di and Sun, Weifang and
             Xiang, Jiawei},
  title   = {Keyphrase-Enhanced Multi-Level Heterogeneous Text Graph
             Construction Strategy Based Graph Convolutional Neural Network
             for Imbalanced Aviation Report Risk Analysis},
  journal = {Reliability Engineering \& System Safety},
  volume  = {270},
  pages   = {112165},
  year    = {2026},
  doi     = {10.1016/j.ress.2025.112165}
}

@article{cheng2026ashckg,
  author  = {Cheng, Jifei and Shi, Donghui and Zurada, Jozef M. and Sun, Yakun},
  title   = {Enhancing System Safety Analysis in Aviation: A Causal Knowledge
             Graph Framework Powered by Large Language Models for Proactive
             Risk Identification},
  journal = {Reliability Engineering \& System Safety},
  pages   = {113141},
  year    = {2026},
  doi     = {10.1016/j.ress.2026.113141}
}

@article{lin2026ai4airsafe,
  author  = {Lin, Hanzhi and Zhang, Jian and Yao, Xin and Guo, Danhuai},
  title   = {{AI4AirSafe}: A Quintuple {KG--LLM} Framework for Causal
             Reasoning in Aviation Accidents},
  journal = {Journal of Safety Science and Resilience},
  pages   = {100331},
  year    = {2026},
  doi     = {10.1016/j.jnlssr.2026.100331}
}

@article{li2026shared,
  title={Toward shared situational awareness in human-AI hybrid intelligence: A survey in high-risk aviation environments},
  author={Li, Donglin and Li, Mingrui and Wang, Zuoxu and Li, Fan},
  journal={Reliability Engineering \& System Safety},
  volume={274},
  pages={112363},
  year={2026},
  publisher={Elsevier},
  doi={10.1016/j.ress.2026.112363}
}

@article{xia2026systematic,
  author  = {Xia, Ziqing and Chen, Chun-Hsien and
             Hsieh, Meng-Hsueh and Ma, Guorui and
             Liu, Bufan and Yu, Xiaoqing and
             Xin, Shiwei and Dong, Liang},
  title   = {A Systematic Review on Human-{AI} Hybrid
             Systems and Human Factors in Air Traffic Management},
  journal = {Journal of Engineering Design},
  volume  = {37},
  number  = {3},
  pages   = {871--919},
  year    = {2026},
  doi     = {10.1080/09544828.2025.2509056}
}

@article{nanyonga2026decomposed,
  title={Decomposed Relation Extraction from Aviation
         Accident Narratives: Evaluating Transformer-Based
         Safety Knowledge Discovery under Relational Sparsity},
  author={Nanyonga, Aziida and Yilmaz, Mustafa Tahsin
          and Ezzini, Saad and Turhan, Ugur and Wild, Graham},
  journal={arXiv preprint arXiv:2610.27013},
  year={2026}
}

@article{trappey2026human,
  author  = {Trappey, Amy and Lee, Ching-Hung and
             Stjepandic, Josip and Mo, John and Zhang, Yi},
  title   = {Human-{AI} Collaboration for Engineering Designs
             and Services in the Evolution of Industry 5.0
             and Beyond---A Synthesis of the Special Issue Portfolio},
  journal = {Advanced Engineering Informatics},
  volume  = {69},
  pages   = {103906},
  year    = {2026},
  doi     = {10.1016/j.aei.2025.103906}
}

@article{lee2024connecting,
  author  = {Lee, Ching-Hung and Li, Fan and Chiu, Ming-Chuan
             and Trappey, Amy and Huang, Edward
             and Koomsap, Pisut},
  title   = {Connecting Humans and Machines: Deep Integration
             of Advanced {HCI} in Intelligent Engineering},
  journal = {Advanced Engineering Informatics},
  volume  = {62},
  pages   = {102824},
  year    = {2024},
  doi     = {10.1016/j.aei.2024.102824}
}

@article{trappey2026hybrid,
  author  = {Trappey, Amy J. C. and Lee, Ching-Hung
             and Wang, Zuoxu and Li, Fan},
  title   = {Exploring Advanced Human-{AI} Hybrid
             Intelligence Solutions Now and Beyond:
             A Synthesis of the Special Issue Portfolio},
  journal = {Journal of Engineering Design},
  year    = {2026},
  doi     = {10.1080/09544828.2025.2610794}
}

@article{trappey2025visualisation,
  author  = {Trappey, Amy J. C. and Wu, Chun-Yi
             and Lee, Yun-Chiao and Hung, Li-Ping},
  title   = {Generative {AI} Approach for Inventive
             Process Visualisation--Enhancing Human-{AI}
             Hybrid Understanding and Comparing of Patents},
  journal = {Journal of Engineering Design},
  year    = {2025},
  doi     = {10.1080/09544828.2025.2518657}
}

@article{nanyonga2025deep,
  author  = {Nanyonga, Aziida and Joiner, Keith Francis
             and Turhan, Ugur and Wild, Graham},
  title   = {Deep Learning Approaches for Classifying
             Aviation Safety Incidents: Evidence from
             Australian Data},
  journal = {AI},
  volume  = {6},
  number  = {10},
  pages   = {251},
  year    = {2025},
  doi     = {10.3390/ai6100251}
}

@article{nanyonga2025injury,
  author  = {Nanyonga, Aziida and Joiner, Keith
             and Turhan, Ugur and Wild, Graham},
  title   = {Natural Language Processing for Aviation Safety:
             Predicting Injury Levels from Incident
             Reports in Australia},
  journal = {Modelling},
  volume  = {6},
  number  = {2},
  pages   = {40},
  year    = {2025},
  doi     = {10.3390/modelling6020040}
}

@article{liu2019roberta,
  author  = {Liu, Yinhan and Ott, Myle and Goyal, Naman and Du, Jingfei and
             Joshi, Mandar and Chen, Danqi and Levy, Omer and Lewis, Mike and
             Zettlemoyer, Luke and Stoyanov, Veselin},
  title   = {{RoBERTa}: A Robustly Optimized {BERT} Pretraining Approach},
  journal = {arXiv preprint arXiv:1907.11692},
  year    = {2019},
  doi     = {10.48550/arXiv.1907.11692}
}

@article{kipf2017semi,
  author  = {Kipf, Thomas N. and Welling, Max},
  title   = {Semi-Supervised Classification with Graph Convolutional Networks},
  journal = {arXiv preprint arXiv:1609.02907},
  year    = {2016},
  doi     = {10.48550/arXiv.1609.02907}
}

@inproceedings{schlichtkrull2018modeling,
  author    = {Schlichtkrull, Michael and Kipf, Thomas N. and Bloem, Peter and
               van den Berg, Rianne and Titov, Ivan and Welling, Max},
  title     = {Modeling Relational Data with Graph Convolutional Networks},
  booktitle = {The Semantic Web},
  series    = {Lecture Notes in Computer Science},
  volume    = {10843},
  pages     = {593--607},
  publisher = {Springer},
  year      = {2018},
  doi       = {10.1007/978-3-319-93417-4_38}
}

@inproceedings{hu2020heterogeneous,
  author    = {Hu, Ziniu and Dong, Yuxiao and Wang, Kuansan and Sun, Yizhou},
  title     = {Heterogeneous Graph Transformer},
  booktitle = {Proceedings of The Web Conference 2020},
  pages     = {2704--2710},
  year      = {2020},
  doi       = {10.1145/3366423.3380027}
}

@article{chow1970optimum,
  author  = {Chow, C. K.},
  title   = {On Optimum Recognition Error and Reject Tradeoff},
  journal = {IEEE Transactions on Information Theory},
  volume  = {16},
  number  = {1},
  pages   = {41--46},
  year    = {1970},
  doi     = {10.1109/TIT.1970.1054406}
}

@inproceedings{geifman2017selective,
  author    = {Geifman, Yonatan and El-Yaniv, Ran},
  title     = {Selective Classification for Deep Neural Networks},
  booktitle = {Advances in Neural Information Processing Systems},
  volume    = {30},
  pages     = {4878--4887},
  year      = {2017}
}

@article{brier1950verification,
  author  = {Brier, Glenn W.},
  title   = {Verification of Forecasts Expressed in Terms of Probability},
  journal = {Monthly Weather Review},
  volume  = {78},
  number  = {1},
  pages   = {1--3},
  year    = {1950},
  doi     = {10.1175/1520-0493(1950)078<0001:VOFEIT>2.0.CO;2}
}

@inproceedings{guo2017calibration,
  author    = {Guo, Chuan and Pleiss, Geoff and Sun, Yu and
               Weinberger, Kilian Q.},
  title     = {On Calibration of Modern Neural Networks},
  booktitle = {Proceedings of the 34th International Conference on
               Machine Learning},
  series    = {Proceedings of Machine Learning Research},
  volume    = {70},
  pages     = {1321--1330},
  publisher = {PMLR},
  year      = {2017}
}

@article{fey2019fast,
  author  = {Fey, Matthias and Lenssen, Jan Eric},
  title   = {Fast Graph Representation Learning with
             {PyTorch Geometric}},
  journal = {arXiv preprint arXiv:1903.02428},
  year    = {2019},
  doi     = {10.48550/arXiv.1903.02428}
}

\end{document}